\pdfoutput=1
\documentclass[11pt]{article}

\usepackage[final]{acl}

\usepackage{times}
\usepackage{latexsym}

\usepackage[T1]{fontenc}

\usepackage[utf8]{inputenc}

\usepackage{microtype}

\usepackage{inconsolata}

\usepackage{graphicx}

\usepackage{breakcites}
\usepackage{booktabs}
\usepackage{multirow}
\usepackage[normalem]{ulem}
\usepackage{tikz}
\usetikzlibrary{shapes.geometric, arrows.meta}
\usepackage{enumitem}

\usepackage{hyperref}

\usepackage{etoolbox}
\usepackage{tablefootnote}
\usepackage{makecell}
\usepackage{subcaption}
\usepackage{twemojis}
\newcommand{\emoji}[1]{\texttwemoji{#1}}

\usepackage{xcolor}

\usepackage[most]{tcolorbox}

\tcbset{
  myinfobox/.style={
    enhanced,
    boxrule=0pt,
    colback=#1!10,
    colframe=#1!10,
    borderline west={4pt}{0pt}{#1!70!black},
    sharp corners,
    left=6pt,
    right=6pt,
    top=6pt,
    bottom=6pt
  }
}
\tcbset{
  myinfobox-tight/.style={
    myinfobox=#1,
    bottom=0.7pt,
    top=-1pt
  }
}
\definecolor{datasetSalmon}{RGB}{255,118,112}
\definecolor{datasetTeal}{RGB}{0,191,195}
\definecolor{pastelMintText}{RGB}{20,120,105}
\definecolor{pastelPeachText}{RGB}{150,85,70}
\definecolor{c2}{RGB}{80,70,130}
\definecolor{c1a}{RGB}{110,95,70}
\definecolor{pastelSkyText}{RGB}{50,80,140}
\definecolor{c0a}{RGB}{75,100,55}
\definecolor{c0}{RGB}{14,194,147}
\definecolor{c1}{RGB}{228,111,44}
\definecolor{c0a}{RGB}{0,135,100}
\definecolor{c1a}{RGB}{180,77,0}
\definecolor{c2}{RGB}{176,16,101}

\usepackage[bottom]{footmisc}

\usepackage{xparse}
\usepackage{needspace}
\newenvironment{infopara}[2][datasetTeal]{\paragraph{#2}}{}
\newcommand{\summarybox}[1]{%
\begin{tcolorbox}[
    width=0.98\linewidth,
    center,
    before skip=-1\baselineskip,
    after skip=0.1\baselineskip,
    colframe=gray!50!black,
    drop shadow,
    top=3pt,
    bottom=1pt
]
#1
\end{tcolorbox}\vspace{-.1cm}
}
\usepackage{threeparttable}

\title{
    A Survey on Representing Linguistic Style:
    Challenges and Opportunities
}

\author{Anna Wegmann \\
  Utrecht University \\
  \texttt{a.m.wegmann@uu.nl} \\\And
  Cristina Aggazzotti \\
  Johns Hopkins University \\
  \texttt{caggazz1@jhu.edu}
  \AND
  Rafael Rivera Soto \\
  Johns Hopkins University \\
  \texttt{rafaelriverasoto@jhu.edu}\\\And
  Dong Nguyen \\
  Utrecht University \\
  \texttt{d.p.nguyen@uu.nl} \\
}

\begin{document}\maketitle
\begin{abstract}
    Although representation learning has transformed semantic modeling in NLP, representations of linguistic style remain underexplored---partly due to conflicting definitions of style within and beyond NLP or unclear immediate advantages of separate style representations. In this survey, we provide an overview of style conceptualizations in NLP and \mbox{(socio-)}linguistics and suggest a definition of style for practitioners. Guided by this definition, we then review methods for creating and evaluating {predefined and neural} style representations. We conclude by discussing how style representations can make crucial contributions to the modern NLP pipeline (e.g., in dataset curation or evaluation) and to the application of NLP methods in other fields. We curate relevant datasets, models, and tools on our companion webpage at \url{https://annawegmann.github.io/StyleSurvey/}. Throughout, we provide practical guidance, identify open research questions with concrete recommendations for addressing them and issue calls to action on critical gaps in current work.
\end{abstract}

\section{Introduction} \label{sec:introduction}

   The Lego Grad Student\footnote{
    An online creator
    on Twitter and Instagram that posts
    LEGO figures playing out scenes in a grad student's life.
   } posted in July 2020:

        \vspace{-.6\baselineskip}
        \begin{quote}
            \textit{Videoconferencing from his apartment with his advisor, the grad student feels like the victim of a home invasion.}%
        \end{quote}
        \vspace{-.6\baselineskip}

        \noindent Now consider a rephrasing by GPT-5.5 using the Wikipedia-style prompt from \citet{maini_rephrasing_2024}:

        \vspace{-.6\baselineskip}
        \begin{quote}
             \textit{While videoconferencing with his advisor from his apartment, the graduate student feels as though his private home has been intruded upon.}
        \end{quote}
        \vspace{-.6\baselineskip}

       \noindent The style
       of the original post (e.g., more informal, compact) likely contributed to the 3k likes it received. \emph{Style}, or how something is said, can affect a reader's perception as it can, e.g., influence \linebreak
       engagement \citep{banerjee_language_2025,munaro2024} and change the persuasiveness of arguments \citep{el_baff_analyzing_2020, PARHANKANGAS2017215}.
        Similarly, style influences human quality ratings of generated content
       \cite{cai_how_2024,wu_style_2025}, including preference ratings on platforms like LMArena \cite{stylearena2024}.
       Thus, \textit{if you care about LLMs, then style matters.}

        \begin{figure}[t]
            \centering
            \includegraphics[width=0.465\linewidth]{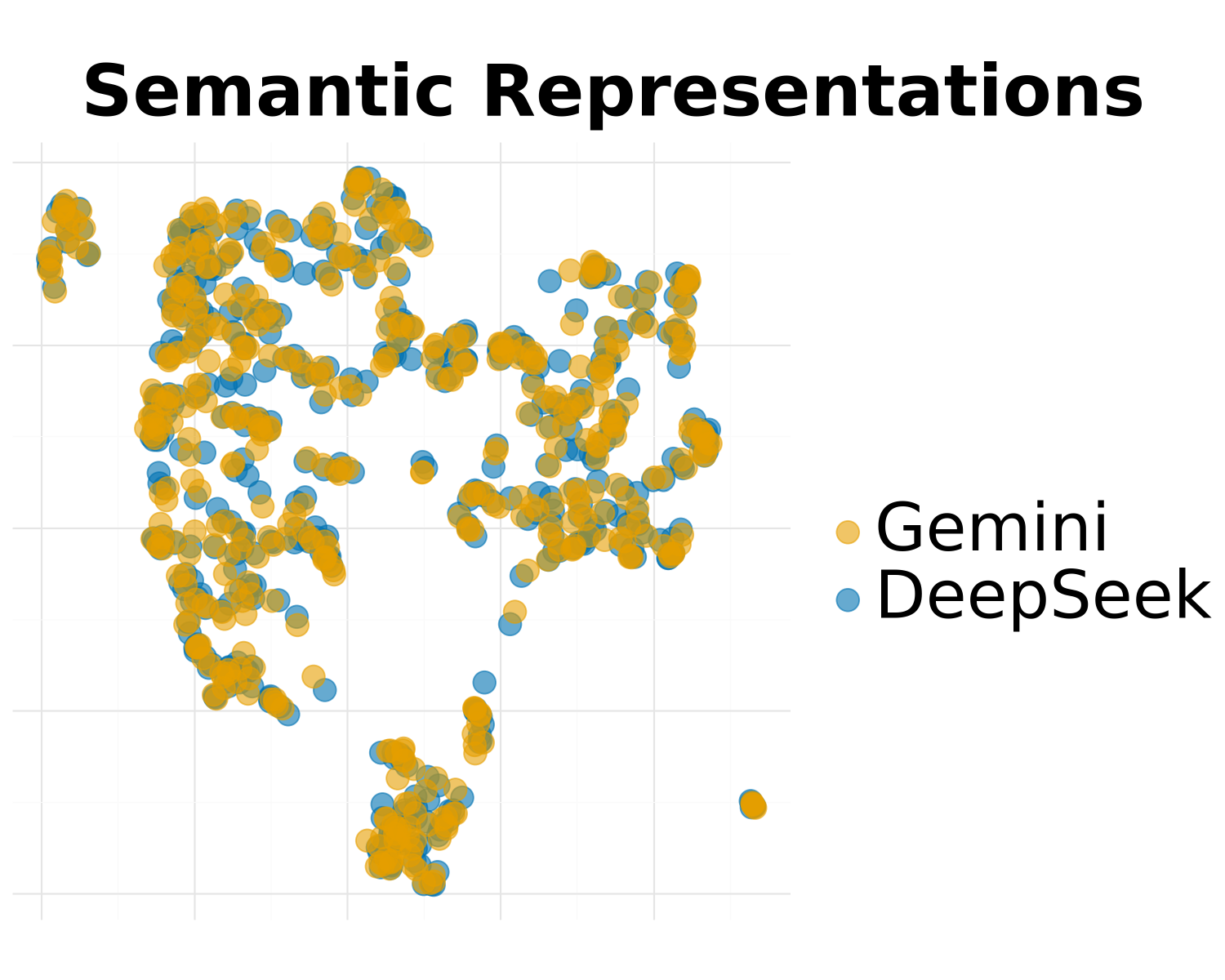}%
            \hspace{0.02\linewidth}%
            \includegraphics[width=0.465\linewidth]{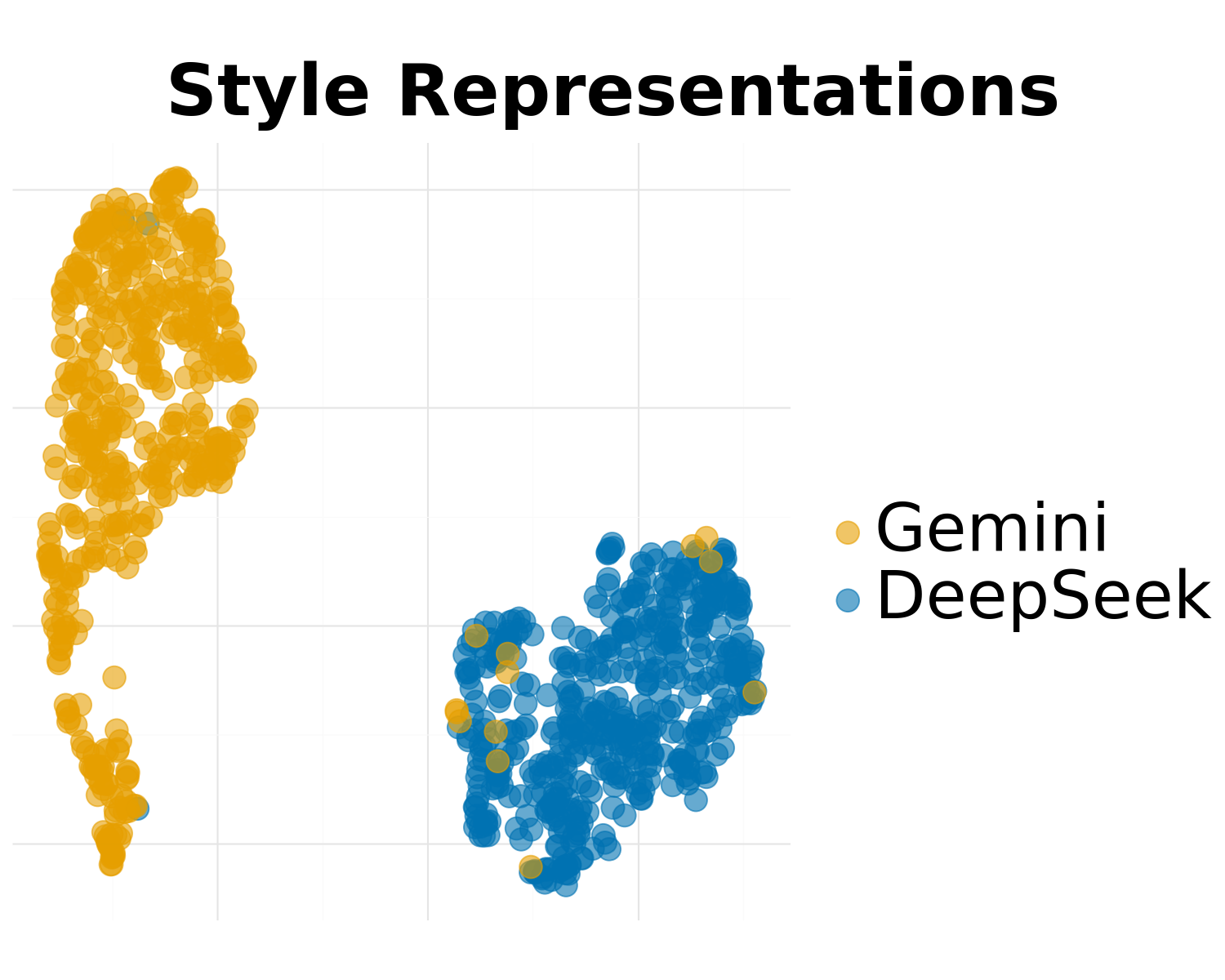}%
            \vspace{-0.7\baselineskip}
            \caption{%
                \label{figure-1} We compare semantic (\href{https://huggingface.co/sentence-transformers/all-mpnet-base-v2}{\texttt{all-mpnet-base-v2}}, see \citealp{reimers_sentence-bert_2019})
                and style embeddings \cite{wegmann_same_2022} of reasoning traces generated with Gemini Flash 2.0 Thinking Experimental
                and DeepSeek R1 \cite{deepseek-ai_deepseek-r1_2025} for  500 math problems taken from \citet{muennighoff_s1_2025}. We use UMAP
                for visualization.
                Style representations can distinguish between the two models---confirming results in \citet{rivera_soto_few-shot_2023}---while semantic representations overlap. See~\autoref{app:s1} for full setup.
            }\vspace{-.4cm}
        \end{figure}

       However, style is often disregarded in NLP.
       As a result, LLMs are brittle across style-like features:
       Rephrasing prompts in different styles can yield different reply qualities \cite{cao_out_2026,mizrahi_state_2024,wahle-etal-2024-paraphrase};
       LLM judges prefer long, formal, synthetic texts over relevance \cite{cao_writing_2025,feuer_style_2025, wu_style_2025};
       machine translations sound older and more male than the original \cite{hovy_you_2020};
       models are biased against non-majority
       varieties \cite{fleisig-etal-2024-linguistic,hofmann2024ai,liang_gpt_2023} and  perform worse on non-standard spellings \cite{ebrahimi_hotflip_2018,li_textbugger_2019}, simple and informal styles, and genres like
       poetry \cite{anschutz_disimproved_2025,cao_out_2026,cao_writing_2025,qi_mind_2021,zhao-etal-2025-unmasking}.
       This brittleness might     increase as we train on more     synthetic data \cite{guo-etal-2024-curious}.

   \textit{Style representations} (i.e., vectors with entries that are optimized for style information) can help:
   They can improve model robustness by supporting the curation of stylistically diverse \text{(post-)}training datasets, support text generation in and evaluate adherence to a target style, help machine text detection,
   and enable new tasks (e.g., retrieval of documents in a target style).
   In the social sciences and humanities, they can support the analysis of literary texts and style dynamics in dialogue.
   A detailed discussion of
   these opportunities follows in~\autoref{sec:motivation-style-measurement}.

    Semantic representations
    are often also sensitive to style  as word prediction tasks also need style information \cite{goldberg_assessing_2019,nguyen_word_2020,miaschi-etal-2020-linguistic,tenney_what_2018,wegmann_does_2021}.
    However,
    semantic representations
    only show limited sensitivity to style (e.g., \citealp{mickus-copot-2024-stranger,zhang_how_2023}), in part because they are trained to prioritize semantic information, making it difficult to study style separately from content (cf.~\autoref{figure-1}). Common benchmarks also do not include style-related tasks \cite{enevoldsen_mmteb_2025, muennighoff_mteb_2023}

   In contrast to semantic representations, few community-vetted and broadly tested methods exist for representing the style of texts. \textbf{The main goals of this paper are} to {survey and synthesize existing work on style representations, highlight {key challenges} and research directions, and promote the wider adoption of general style representations.} {We put special emphasis on neural style representations in this survey. Papers were selected with a snowball approach; see \autoref{app:paper-selection} for details.}
    \textbf{We contribute}

    \begin{itemize}[itemsep=0.2em, parsep=0pt, topsep=1pt]
        \item a {survey} of style definitions in linguistics and NLP, and our own unifying definition
        (\autoref{sec:style-definitions})
        \item a {survey} of methods for representing (\autoref{sec:style-measurements}) and evaluating (\autoref{sec:measurement-evaluations}) {automatically-learned and pre-defined} style representations
        \item  {practical guidance in the form of} {open questions} (\emoji{question}), {calls to action} (\emoji{megaphone}), practical recommendations
        (\emoji{compass}), and {resources} (\emoji{wrench}) including \ a companion
        webpage (\href{https://annawegmann.github.io/StyleSurvey/}{\emoji{globe with meridians}}) collecting, among others, datasets and tools
        \item {a discussion of how style representations are useful
        for modern NLP and other fields, illustrated with a selection of examples} (\autoref{sec:motivation-style-measurement}).
\end{itemize}

    {
    Style representation work has mostly focused on English, so naturally, so does most of the work we discuss. That said,
    approaches to create and evaluate representations
    largely transcend languages
    provided architectural components (e.g., tokenizers), evaluation datasets, and predefined features are adapted for optimal performance.
    {We highlight non-English style representation work throughout \autoref{sec:style-measurements} and discuss multilingual resources and extensions in \autoref{sec:future-style-representations}, \emoji{megaphone} urging NLP researchers to study more languages.
    }

\begin{table}[t]
    \centering
    \small
    \begin{tabular}{lrrr}
    \toprule
    \textbf{Model}
        & \textbf{Acc} & \textbf{TFLOPs} & \textbf{USD} \\
    \midrule
    StyleDistance
        & \textbf{.66} & $\approx13$ & - \\
    GPT-5.2
        & .56 & $>89k$
        & 1.61 \\

    \bottomrule
    \end{tabular}
    \caption{\label{tab:av-llm}
    Style embeddings can outperform LLMs on authorship verification (i.e., are two texts written by the same author?) with fewer TFLOPs (estimated with a
    lower bound for GPT-5.2).
    We compare StyleDistance embeddings \cite{patel_styledistance_2025} and GPT-5.2 with
    prompts taken from \newcite{huang_can_2024}. We compare both on authorship verification using 500 pairs of Reddit comments  \cite{wegmann_same_2022}.
    Acc = accuracy at threshold 0.8; USD = API cost in USD.
    See \autoref{app:prompting}.
    }\vspace{-.4cm}
    \end{table}

    {\paragraph{Why not just use generative models?}
    Despite the increase in capabilities in generative models, text representations remain widely used in practice \citep{enevoldsen_mmteb_2025, warner_smarter_2025}.
    \citet{assadi_embedders_2026} show that while the best LLMs can perform similarly to the best semantic embeddings on tasks like classification, clustering, and retrieval, they do so at a significantly higher cost. As a result, we believe work on style representations to be impactful. Style representations are already  popular,\footnote{
        \href{https://huggingface.co/AnnaWegmann/Style-Embedding}{CISR} counted $>$200k downloads in 01/2025   (\href{https://bsky.app/profile/annawegmann.bsky.social/post/3lgzkyxwbz22r}{bluesky}).
    } and we expect the best of them to similarly outperform or perform on par with LLMs at a fraction of the cost on style tasks like authorship verification. We demonstrate this in \autoref{tab:av-llm}, where a style embedding outperforms GPT-5.2 on authorship verification while using
    $>6.000\times$ less compute.}

\section{Style conceptualizations} \label{sec:style-definitions}
\vspace{-0.3\baselineskip}
\summarybox{
Linguists often define style as a distinctive pattern in language for some object of study (e.g., for
an author or group), while NLP researchers often use ``style'' more loosely.
}

\subsection{Style in linguistics
} \label{def:style-sociolinguitics}
    Researchers working with style often aim to describe a text's structural linguistic features (how something is said) rather than its semantic meaning\footnote{
         Or: referential meaning
         \citep{campbell2010sociolinguistic,labov1973sociolinguistic,lavandera1978does,nguyen-etal-2016-survey,nguyen_learning_2021}. Two variants
         have the same referential meaning if they are the same in a truth-conditional sense (i.e., true in exactly the same situations), while the social or stylistic significance might differ considerably \citep{labov1973sociolinguistic, Weiner_Labov_1983}.
    }
    (what is said).
    {This separation is contested within linguistics,} where style and content are often seen as intertwined
    ({and fully separating the two might even be impossible,} see \autoref{app:style-background}).
    Style can alternatively be understood as what makes a phrasing distinctive within a set of possibilities \citep{irvine2001style}, for instance, how speakers' linguistic choices reflect external factors like social background,
    identity, or register.
    {Overall, we emphasize that \textit{style is an elusive term that has been defined in many different, sometimes inconsistent, ways in linguistics (and  other fields}, cf.~\autoref{app:style-fields}).
    It overlaps with related terms like register, genre, and idiolect discussed below.
    }

    \paragraph*{What are the objects of study?}
    {Style is usually studied through comparison; however, what is being compared varies.}
    In \mbox{(socio-)}linguistics, style has been {studied as different types of patterned variation}: inter-\uline{individual} variation---the idiosyncratic choices that potentially distinguish individuals,
    often referred to as their \textit{idiolect} \citep{coulthard2004author}; intra-{individual} variation \citep{bell-audience-design,irvine2001style,labov_2006,meyerhoff2006introducing,wagner2025}---{language patterns by the same speakers that differ across situations or contexts};
    and inter-\uline{group} variation---{language use by people in the same social group
    \citep{bell-audience-design,eckert2008variation,irvine2001style,kristiansen2024}.}
    As an example of inter-group variation, \emph{g}-dropping (\emph{going} vs.~\emph{goin'}) may signal a person's association with a southern U.S. region \citep{campbell2007accent}.
    \uline{{Genres (or domains) and registers}}\footnote{{\emph{Genre} usually refers to conventionalized text types with specific structural and stylistic norms (e.g., journal articles with an abstract, introduction, etc.), while \emph{register} describes language variation based on communicative purpose and context (e.g., academic prose that lacks rigid structure and is meant to communicate a thought/finding) \cite{biber_conrad_2009}.}}
    \ have also been objects of style research \citep{biber_conrad_2009,Grieve_register-AA}. Literature from a historical period, novels by a specific author, and blogs
    can display very different linguistic patterns,
    which might be called the style of a historical period, literary author, or blog
\citep{biber_conrad_2009,grieve2011variation,hicke_looking_2025,irvine2001style}.
    More objects have been considered than we discuss, like the communication environment (e.g., speech in a courtroom in \citealp{ervin2001variety}) or the communicative manner (spontaneous vs.~read speech in \citealp{williams2019}).
    Scholars also study \uline{combinations} of these objects (e.g.,
        Tweets by one individual
    ) or an object in specific contexts (e.g., a social group discussing a certain topic).
    For example, \citet{holliday_topic-AAV-police} finds that biracial Black men displayed fewer African American\footnote{
        While some features describe both, styles and dialects,
        dialects are typically distinguished from styles
        as language variation tied to speakers' social backgrounds and  geographic regions \citep{biber_conrad_2009,grieve2025sociolinguistic}. Nonetheless, some treat dialects as a
        ``social style'' \citep{coupland2007style}.
    } intonational features when discussing police narratives.

    \paragraph*{What is the function of style?}\label{sec:function-style} {Style
    can be studied through the function it serves.}
    Some scholars argue that style is fundamentally embedded in \uline{social meaning}, indexing social background and shaping social identity
    \citep{Campbell_featureClusters, coupland2007style,eckert2008variation,eckert2012three}. For example, \citet{labov1973sociolinguistic} found that differences in the pronunciation of /r/ correlated with social class,
   and~\citet{eckert1989jocks} found that self-identified ``burnouts'' at a Detroit school used more non-standard linguistic features (e.g., \emph{gonna}) than college-bound ``jocks'' (e.g., \emph{going to}).
    Labov originally viewed a speaker's vernacular as a reflection of their
    social identity, {not an active choice} \citep{labov1973sociolinguistic}, but more recent sociolinguistic approaches see style as more \uline{agentive}, not only reflecting identity but performing and constructing it \citep{eckert2012three}.
    For example, the development of linguistic practices of trans activists can be tied to agency in creating their identity \citep{Zimman_trans-agency}
    and speakers may choose styles for performative functions like getting attention
    \citep{ervin2001variety}.
    Style can serve communicative functions in an \uline{interaction} \citep{coupland2007style}: Speakers may accommodate to or distance themselves from the style of interlocutors or audiences
    \citep{bell-audience-design,giles1975speech,giles1991,khaleghzadegan2024}, thereby shaping social relationships and interactions \citep{coupland2007style}.
    For example, police negotiators who match the linguistic style of hostage takers are more successful \cite{taylor2008}.

\subsection{Style in NLP} \label{sec:def-style-NLP}
Some work in NLP uses the term style in ways broadly consistent with
linguistics, aiming to study formal/informal styles and literary authorial styles (e.g., \citealp{jhamtani_shakespearizing_2017,rao-tetreault-2018-dear,wegmann_does_2021}); however, others increasingly use style as an umbrella term for general attributes of texts that vary across datasets \citep{jin-etal-2022-deep}
    such as the sentiment of a text \citep{reif-etal-2022-recipe,shen2017style},
but do not necessarily align with a typical linguistic definition of style.

\paragraph*{Separating content and style}
As in linguistics,
work in NLP finds that content and style are often correlated
\cite{mikros_investigating_2007, wang-etal-2023-authorship},
{and learned representations frequently entangle the two \cite{john_disentangled_2019,man-etal-2026-explainable}.}
Still, separating style and content tends to be a natural distinction for many NLP applications. For example, NLG systems intuitively have to determine what information to convey---the knowledge, or message---and what style to generate it in \citep{gatt2018survey}.
While neural NLG systems often handle content and style implicitly, generating texts end-to-end without explicit planning stages, the style-content distinction remains useful in practice, for example, when rephrasing and adapting texts,
or evaluating the factual correctness of model outputs
 (cf.~\autoref{sec:motivation-style-measurement}).

\begin{infopara}[datasetSalmon]{\emoji{compass} {{How to define style for practitioners}}}\label{sec:working-definition}
We propose a
definition of style\footnotemark \ that integrates existing linguistic perspectives while clearly mapping onto NLP operationalizations (cf.~\autoref{sec:style-measurements} \& \autoref{sec:measurement-evaluations}):
\vspace{-0.3\baselineskip}

\begin{tcolorbox}[
    colframe=gray!50!black,
    drop shadow,
    top=2pt,
    bottom=2pt
]
\textbf{\uline{Definition}}
A linguistic style consists of \textbf{\textit{distinctive
patterns in language use}} for an \textcolor{c2}{object of study} (e.g., individuals,
a group of authors, a given register)
in its \textcolor{c0a}{lexical, syntactic, morphological, orthographic, discourse and phonetic feature composition. } The distinctive patterns should remain \textcolor{c1a}{informative} about the object of study \textcolor{c1a}{even when semantic meaning varies}.
\end{tcolorbox}\vspace{-0.1\baselineskip}
\footnotetext{
    Our definition does not
    exclude concepts like dialects, registers, or varieties for practical reasons: (i) the separation between such terms is inconsistent in linguistics, and (ii)
    computational style representations are often expected to be sensitive to dialect, register, and other variety information (cf.~\autoref{sec:measurement-evaluations}).
} Consider an individual speaker as our
{object of study}. When they shift from discussing American football to ballroom dance, the
{topic} changes and some {linguistic features} might change with it---e.g., they might talk more casually about football than ballroom dance. Yet  some underlying
{linguistic features} that remain consistent in both situations may be distinctive to the speaker, and carry social meaning (e.g., about the speaker's upbringing, cf.~\autoref{sec:style-definitions}). If we instead take the informal register as our {object of study}, a different pattern counts as style: We might focus on what the casual football discussion has in common with other informal conversations.  \end{infopara}
Following our definition, we survey methods for creating and evaluating style representation along three axes in the remainder of the paper: the \textcolor{c2}{object of study}, the considered \textcolor{c0a}{linguistic features} and the relationship to \textcolor{c1a}{semantic meaning}. We consistently use the same colors for the same concepts.

\section{Representing style}
\label{sec:style-measurements}
\vspace{-0.3\baselineskip}
\summarybox{
    Linguistic style is usually operationalized
    with patterns in linguistic features like function words
    or automatically-learned representations like neural text representations.
}

    \subsection{\textcolor{c0a}{Predefined features}} \label{sec:predefined-features}

    Style is often operationalized as \uline{systematic var\-i\-a\-tion of linguistic features} across
    linguistic levels, including
    morphology, orthography, syntax, and discourse \citep{biber_conrad_2009,crystal_english_style,grieve_aa,kniffka2007,labov1973sociolinguistic,neal_aa-survey,Stamatatos_AA-survey}.
    Predefined features are appealing because they are supported by linguistic theory, well-tested and interpretable.
    They can be used with statistical approaches like logistic regression or dimensionality reduction with factor analysis to determine how important each feature is. This transparency is especially important in high-stakes settings, {like forensic linguistics, where explaining a model's decision is crucial \cite{argamon2018,grant2022}.}

    \paragraph{Stylometry} {A prominent feature-based approach is stylometry, which uses the frequencies of linguistic features to discriminate between author styles.}
    There is no fixed set of features that work for every individual, despite much work attempting to find one \cite{juola2006,nini2023}; instead, the features often depend on the nature of the data (e.g., genre, register, amount of data, language) \cite{argamon2018}. Still, function words
    and character n-grams,
    in particular, have proven
    effective at discriminating authors \cite{grieve_aa,houvardasstamatatos2006,kestemont2014,federalist_papers,nini_grammar_2026,peng2003} and speakers \cite{aggazzotti2025-stylospeaker,aggazzotti_can_2024,doddington2001,sergidou2023,hansen2023}.
    {N-grams (including characters, tokens/words, and part-of-speech tags)
    can work across many languages and can be particularly effective for morphologically-rich ones \cite{hacohenkerner2026,puspitasari2026}.}

    \paragraph{MDA} Other feature operationalizations serve different purposes. For example, Multidimensional Analysis (MDA) \citep{biber_1995} is
    used to determine how texts differ in their communicative function
    and originally relied on mostly grammatical category-related features (e.g. nouns, verbs); however, modern extensions (e.g., \citealp{clarke-grieve-2017-dimensions,grieve2011variation,xu2026}) additionally
    include more complex features, such as syntactic constructions and semantic classes.

    \begin{infopara}[datasetSalmon]{\emoji{compass} {Choosing predefined features}}
   {There is no fixed, general set of most discriminative features, although n-grams are often used due to ease of implementation and coverage across linguistic levels. The right features depend on various factors, including the data (e.g., genre, length), task (e.g., authorship, machine text detection), and required computational efficiency. There are numerous feature extractions tools available, some of which have been developed specifically for
   such factors. We recommend reviewing previous work related to your data/task and testing different features on a held-out validation subset to determine which features discriminate best. See App. \autoref{tab:overview-style-operationalizations} for examples and \emoji{wrench}~\protect\autoref{app:nlp-additions} and \href{https://annawegmann.github.io/StyleSurvey/}{\emoji{globe with meridians}} for feature extraction tools.}
   \end{infopara}

    \subsection{Automatically-learned features} \label{sec:embedding-based}

        By automatically-learned features or embeddings, we mean vector representations of text produced by (usually neural) models. Unlike predefined features, automatically-learned features do not rely on
        hand-crafted features but automatically discover style patterns. They
        tend to outperform predefined features on downstream tasks, but are usually less interpretable.
        Because style is difficult to operationalize,
        models are
        usually optimized on proxy downstream tasks, such as authorship verification or style transfer.
        \emoji{wrench}
        \autoref{app:nlp-additions} and \href{https://annawegmann.github.io/StyleSurvey/}{\emoji{globe with meridians}} for model URLs.

        \paragraph{\textcolor{c2}{Authorship verification}}
        The dominant approach to date trains models
        with a contrastive objective~\citep{10.1007/978-3-030-01261-8_28, NEURIPS2020_d89a66c7} to learn representations
        where texts by the same author are close together in vector space and texts by different authors are far apart
        ~\citep{%
        andrews-bishop-2019-learning,Boenninghoff2019b,fincke2024separatingstylesubstanceenhancing, huertas2024understanding,
        khan-etal-2021-deep,
        man2024-counterfactual, rivera_soto_learning_2021,sawatphol-etal-2022-topic,thakrar2025stayalmultilingualstyle,wang-etal-2023-authorship,wegmann_same_2022}.
        Such representations have been shown to encode style information~\citep{wang-etal-2023-authorship,wegmann_does_2021}.
       Recently, \citet{agarwal2025crossgenreauthorshipattributionllmbased} extend
        the task to cross-genre authorship attribution (i.e.,  matching authors across domains like blogs and Reddit), fine-tuning a 12B decoder Mistral model instead of the 100M encoder RoBERTa model typical of prior work.
        {Recent work extends style representations to multilingual settings: \citet{qiu_mstyledistance_2025} cover 9 higher-resource languages (e.g., Arabic, German, Chinese), while \citet{kim_leveraging_2025} train on 36 languages including low-resource languages like Kazakh and Georgian.}

        \paragraph{\textcolor{c1a}{Content disentanglement}} Datasets may contain undesired correlations, for example, between style and {content} if an author only writes about one topic. To improve {disentanglement}, some work creates harder positive (same author) and negative (different author) pairs~\citep{agarwal2025crossgenreauthorshipattributionllmbased,fincke2024separatingstylesubstanceenhancing,man2024-counterfactual,patel_styledistance_2025}.
        \citet{wegmann_same_2022} use negatives roughly about the same topic, and \citet{patel_styledistance_2025} supplement verification training data with synthetic
        paraphrases that vary along predefined features.
        \citet{man-etal-2026-explainable} propose a novel disentanglement stage that follows contrastive pretraining where two distinct encoders for style and content are learned; their independence is enforced by training an LLM-based discriminator to predict whether latent pairs share the same author or topic, while also generating a natural language rationale for its decisions.
        In multilingual settings, negative pairs must be carefully constructed to avoid learning only trivial cross-lingual differences, for example, by ensuring negatives share the same language \citep{kim_leveraging_2025,qiu_mstyledistance_2025}.

        \paragraph*{Style transfer} Another line of work learns representations as a byproduct of style-transfer, aiming to rewrite text to change a stylistic attribute without altering its content~\citep{cheng-etal-2020-improving, john_disentangled_2019, shen2017style, zhu-etal-2024-styleflow}. {For example, a model trained to rewrite formal text as informal text---conditioned on the input and a learned embedding of the target style---results in embeddings with features indicative of informality.}
        These methods usually rely on explicit style-content disentanglement and tend to learn representations that are more narrow in scope, often tied to single attributes (e.g., politeness) or differences between two corpora~\citep{shen2017style}.    \citet{john_disentangled_2019} train an auto-encoder to produce a style and a content vector, applying a style classification loss on the style and an adversarial style classification loss on the content vector, while
        \citet{cheng-etal-2020-improving} minimizes the mutual information between the two.

        \paragraph{LLM-guided embedding construction} An increasing number of methods use LLMs to annotate or generate controlled training data \cite{kantharuban_idiolex_2026,ma_crossnews_2025,patel_learning_2023,patel_styledistance_2025}.
        LISA \citep{patel_learning_2023} stands out as it learns embeddings whose dimensions are \emph{interpretable} features (e.g., active voice). It uses style annotations by GPT-3 to train EncT5~\citep{liu2022enct5frameworkfinetuningt5}.
        Using LLMs for labelling offers a middle ground between predefined features  (\autoref{sec:predefined-features}) and automatically-learned representations, but LLM brittleness on style may be a concern (\autoref{sec:introduction}).

        \begin{infopara}[datasetSalmon]{\emoji{compass} {Choosing a style representation}}
       {Different learned representations (cf.~\autoref{tab:model_comparison}) have been used for different applications. We provide recommendations on which representation to use for which task based on the surveyed literature. However, because representations have generally not been evaluated exhaustively or on a wide range of tasks,  the absence of a representation does not necessarily mean it is unsuited for the given task.}
        \begin{itemize}[itemsep=0.2em, parsep=0pt, topsep=1pt]
            \item For machine-text detection,
            \href{https://huggingface.co/rrivera1849/LUAR-MUD}{LUAR}
            has been used successfully ~\cite{rivera_soto_few-shot_2023}.
            \item For authorship retrieval {and verification}, \href{https://huggingface.co/rrivera1849/LUAR-MUD}{LUAR} {and \href{https://huggingface.co/AIDA-UPM/star}{STAR}}
            are {popular choices} for English
            and   \href{https://huggingface.co/Blablablab/multilingual-style-representation}{MSR} extends to other languages \cite{kim_leveraging_2025}.
            \item For style-transfer and
            dis\-en\-tang\-led style features, we recommend  \href{https://huggingface.co/AnnaWegmann/Style-Embedding}{CISR}
            or \href{https://huggingface.co/StyleDistance/styledistance}{StyleDistance},
            both trained for content-independence and evaluated on
            style benchmark \cite{wegmann_same_2022, patel_styledistance_2025} .
        \end{itemize}
        \end{infopara}

        \subsection{Challenges of style representations} \label{sec:future-style-representations}

        {We list open challenges and recommendations below;
        see \autoref{app:challenges-representations} for more, including improved training and content-independence.}

        \begin{infopara}[datasetSalmon]{\emoji{compass} {{Finding available datasets}}}
        While early representations were trained and evaluated on a single or few domains \cite{rivera_soto_learning_2021,wegmann_same_2022}, recent work increasingly combines multiple domains \cite{huertas2024understanding,kim_leveraging_2025}, though few include the same authors across domains \cite{ma_crossnews_2025}.
        Common domains include e-mails, news, academic articles, blogs, social media,
        Q\&A forums,
        reviews,
        Wikipedia, fanfictions, novels, and transcribed speech;
        several are combined in \href{https://pan.webis.de/shared-tasks.html}{PAN} shared tasks \cite{argamon_overview_2011,bevendorff_overview_2025}
        and training and evaluation setups across papers
         \cite{aggazzotti_can_2024,aggazzotti2025-asr,huang_authorship_2025,huertas2024understanding,nini_grammar_2026,tyo_state_2022}.
        Non-English resources have only been used recently and mostly include Wikipedia, Reddit,
        or multilingual \href{https://pan.webis.de/shared-tasks.html}{PAN} tasks \cite{kantharuban_idiolex_2026,kim_leveraging_2025,israeli_million_2025}.
        {It can be difficult to get an overview of relevant datasets especially since} some common datasets (e.g., Reddit) are no longer accessible.  We curate typical datasets with their availability and licensing  at \href{https://annawegmann.github.io/StyleSurvey/resources/datasets.html}{\emoji{globe with meridians}}.\end{infopara}

        \begin{infopara}[datasetTeal]{\emoji{question} Curating topic-controlled datasets} Without careful preparation, style datasets often contain named entities, leakage between train and test sets, or spurious topic correlations \cite{brad_rethinking_2022,sawatphol_addressing_2024}.
        There are promising contributions tackling such issues, like \newcite{israeli_million_2025}, who provide large sets of authors across different topics on Wikipedia;  \citet{hansen2023}, who provide  speech transcripts across various registers and topics; \citet{wegmann_same_2022} who curate content-controlled data with the help of topic proxies; and \citet{brad_rethinking_2022} and \citet{sawatphol_addressing_2024}, who suggest different splits and sampling methods for available benchmarks. However, curating more datasets with fewer spurious correlations remains an important open problem.
        \end{infopara}

        \begin{infopara}[datasetSalmon]{\emoji{megaphone} {Define what you want to represent}} Training representations on authorship verification implicitly defines style as the idiosyncrasies authors exhibit in certain corpora~\citep{zhu_idiosyncratic_2021}. However, if the contrastive dataset never pairs authors from the same social group as negatives, representations may primarily encode group-level (e.g., discriminative of writers' native language in \autoref{fig:native_language_identification}) rather than idiolectal features. {Whether that is desirable depends on the intended use.} {We call on researchers to explicitly define their object of study} (\autoref{sec:working-definition}), use techniques like hard negatives to control for confounders (e.g., shared style in a social group), and evaluate whether embeddings primarily capture patterns for the intended object of study.
        \end{infopara}

        \begin{infopara}[datasetTeal]{\emoji{question} {Extending to other languages}}
        {While n-grams can be applied across languages (\autoref{sec:predefined-features}), stylometric features must be adapted to each language.
        In NLP, predefined features have primarily been used for English, but some work develops them in languages like
        Chinese \cite{houhuang2019, tang2019} and low-resource languages like Bengali \cite{hossain2020} and Urdu \cite{nazir2021}.
        Further, while some embeddings have been learned for non-English languages (\autoref{sec:embedding-based}), they remain  rare.
        Similar to semantic models, style embeddings for other languages face language-specific challenges like tokenization and fewer resources.
        }\end{infopara}

       \begin{figure}[t!]
       \centering
       \includegraphics[width=0.98\linewidth]{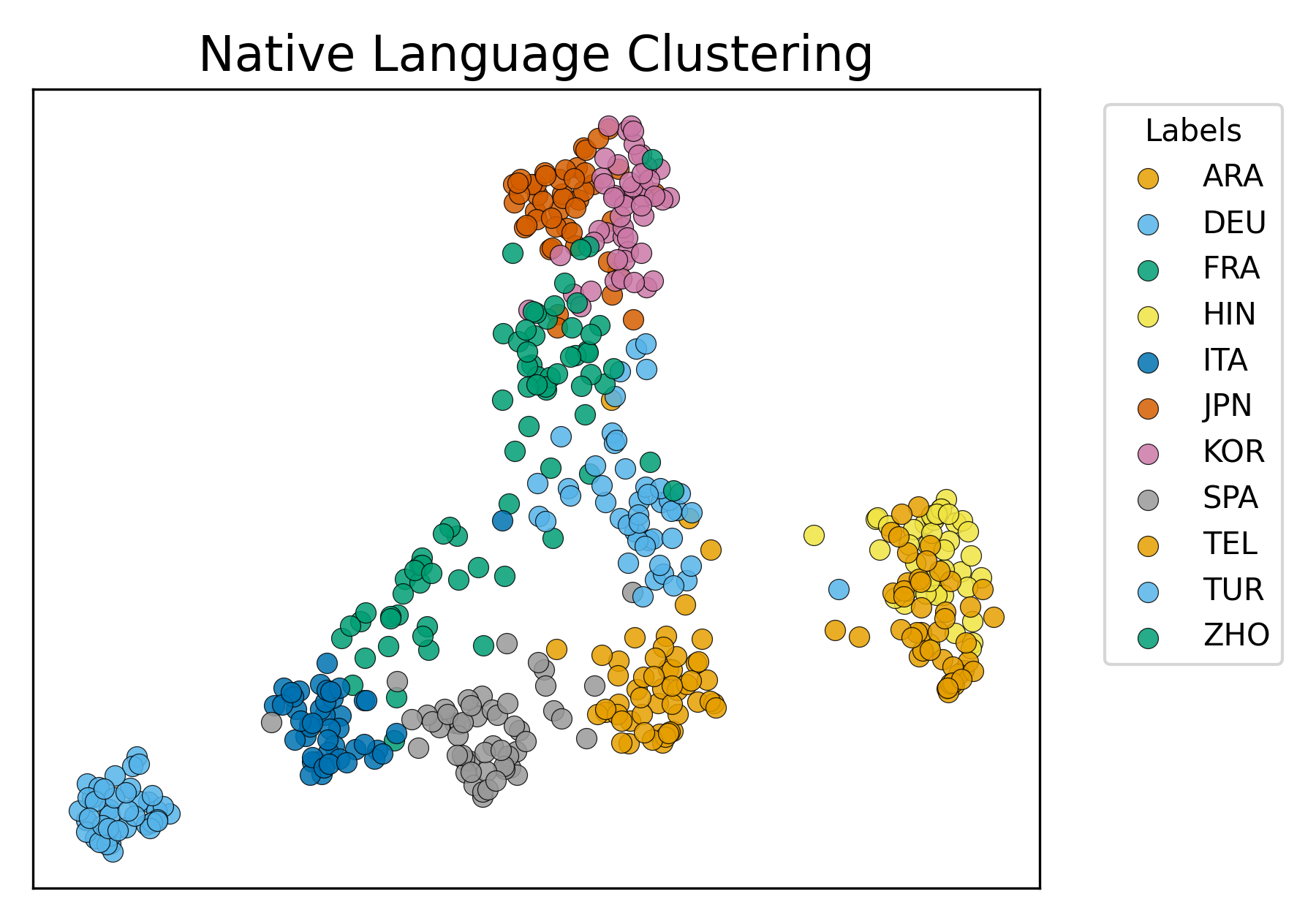} \vspace{-0.5\baselineskip}
       \caption{%
       Stylistic representations
       trained on the ``idiolectal'' authorship verification task, cluster TOEFL (Test of English as a Foreign Language) essays by the native language of the writer. {Each point is a \href{https://huggingface.co/rrivera1849/LUAR-MUD}{LUAR} embedding of five randomly chosen TOEFL essays written by authors with the same native language.} See~\autoref{app:native_language_clustering}.
       }%
       \vspace{-.4cm}
       \label{fig:native_language_identification}
       \end{figure}

        \begin{infopara}[datasetSalmon]{%
        \emoji{question}{Building general-purpose embeddings}} An open challenge is building general-purpose embeddings that are sensitive to multiple objects of study (e.g.,  individual, group, register, time) simultaneously.
        New training objectives could explicitly target multiple objects of study (e.g., recently, \citet{kantharuban_idiolex_2026} target individual and dialect variation).
        Combining objectives might benefit from {disentanglement approaches} like minimizing the mutual information of two representations~\citep{10.5555/3524938.3525104}, adversarial training \cite{john_disentangled_2019},
        or using VAEs \citep{bao-etal-2019-generating,chen-etal-2019-multi}.
        {Such representations could eventually also capture multimodal and paralinguistic features like prosody and gesture.}
        \end{infopara}

        \begin{infopara}[datasetTeal]{\emoji{question} Constructing interpretable embeddings}
        It is unclear how to learn representations with interpretable  dimensions that are as performant as their uninterpretable counterparts. Promising directions include sparse autoencoders, which have recently been shown to automatically learn interpretable features \cite{huben2024sparse}, and further combining predefined features with neural training \cite{kantharuban_idiolex_2026, patel_learning_2023}.
        \end{infopara}

\section{Evaluating style representations}
\label{sec:measurement-evaluations}
\vspace{-0.3\baselineskip}\summarybox{
    To develop better style representations, we must be able to compare and evaluate them, but no standard currently exists.
}

    \label{sec:eval-predefined-features}

    \paragraph*{On \textcolor{c0a}{predefined features}}
    Representations (\autoref{sec:embedding-based}) can be evaluated on their sensitivity to predefined features (\autoref{sec:predefined-features}) using probing classifiers \cite{adi_fine-grained_2017,belinkov2017,kohn2015,shi2017}.
    \citet{alshomary_layered_2025} probe style embeddings on morphology and syntax. However, probing has limitations, such as uncertainty over how to interpret classifier performance \cite{belinkov2022}.
    Other approaches are sparse, but include studying performance loss on style tasks when removing style information \cite{anand_ibert_2026,zhu_idiosyncratic_2021}
    or
    testing whether texts sharing predefined features like contractions have higher cosine similarity     \cite{patel_styledistance_2025,wegmann_does_2021}{---this has recently been extended to multilingual settings \cite{qiu_mstyledistance_2025}.}
    Further, \newcite{terreau_writing_2021}
    test if representations can predict an author's distribution on 301
    predefined features.

    \paragraph*{On \textcolor{c2}{objects of study}}
    Most works evaluate style representations on authorship attribution or verification tasks \cite{alkiek_neurobiber_2025,anand_ibert_2026,ding_style-rep-from-aa,patel_styledistance_2025}, and clustering of same-author texts \cite{hay-etal-2020-representation,huertas2024understanding,wegmann_same_2022}.
    They have also been evaluated on their ability to classify, distinguish or analyze other objects of study (\autoref{sec:style-definitions}) including:
    (i) literary or artificial authors
    \cite{hicke_looking_2025,man-etal-2026-explainable,wang-etal-2023-authorship},
    (ii) book genres \cite{hicke_looking_2025,maharjan-etal-2019-jointly},
    (iii) registers
    \cite{alkiek_neurobiber_2025,patel_styledistance_2025,wegmann_does_2021},
    (iv) dialects \cite{kantharuban_idiolex_2026},
    and (iv) author demographics like gender or age \cite{ding_style-rep-from-aa,kang-etal-2019-male,kang_style_2021}.
    See \autoref{sec:embedding-based} and \href{https://annawegmann.github.io/StyleSurvey/}{\emoji{globe with meridians}} for available datasets.

    \label{sec:discriminant-validity}
    \paragraph*{\textcolor{c1a}{Content-independence}}
    Content-independence is typically evaluated by studying performance changes on style tasks (e.g., authorship verification) when editing only the content (e.g., via masking ``content words'')
    or the style (e.g., via paraphrasing) of texts
    \cite{nini_grammar_2026,stamatatos-masking,wang-etal-2023-authorship,zhu_idiosyncratic_2021}.
    Other approaches test whether representations are more sensitive to style than to content changes \cite{patel_styledistance_2025,qiu_mstyledistance_2025,wegmann_does_2021,wegmann_same_2022}, whether they distinguish speakers discussing the same topic \cite{aggazzotti_can_2024,aggazzotti2025-asr}, or whether they fail
    on semantic tasks like topic classification \cite{wang-etal-2023-authorship}.
    Generally, few representations score highly on content-independence (\emoji{wrench} App. \autoref{tab:model_comparison})
    and the field might benefit~from more exhaustive content disentanglement.

    \subsection{Challenges of style evaluation} \label{sec:challenge-evaluation}

    {We outline open challenges and recommendations in  style evaluation. See App.~\autoref{app:challenges-evaluation} for more, like explainability and using measurement theory.}

    \begin{infopara}[datasetSalmon]{
    \emoji{question}Developing standard benchmarks}
    Researchers typically use varying combinations of tasks, data and domains, along with inconsistent splits, inaccessible datasets, and no or inconsistent style definition, making scores incomparable across publications.
    Few contributions aim to systematically evaluate representations on linguistic style, leaving the area behind semantic benchmarks like MTEB \cite{enevoldsen_mmteb_2025}:
    \newcite{kang_style_2021} collected the largest style classification dataset to date, but several of their classes (e.g., sentiment)
    would not be considered style by us. STEL \cite{wegmann_does_2021} benchmarks sensitivity to single linguistic properties and registers via cosine similarities. Neither covers a wide range of styles or domains nor clearly defines an object of study (cf.~\autoref{sec:working-definition}).
    {An open, accessible, high quality, and diverse style benchmark---probing sensitivity to predefined features, spanning multiple objects of study, and testing independence from content (see \emoji{compass} below)---would be a significant contribution.
    }\end{infopara}

     \begin{infopara}[datasetSalmon]{\emoji{compass} {How to evaluate?}}
     We recommend combining evaluation approaches across our three axes (\autoref{sec:style-definitions}). {See \href{https://annawegmann.github.io/StyleSurvey/datasets.html}{\emoji{globe with meridians}} for more and up-to-date resource links.}
        \begin{itemize}[itemsep=0.2em, parsep=0pt, topsep=1pt]
            \item Object of study: For sensitivity {to idiolectal and sociolectal features}, use authorship attribution datasets like the PAN datasets \cite{argamon_overview_2011,bevendorff_overview_2025}, {which are widely used for style representation evaluation}.
            For sensitivity to registers, use datasets like STEL and (multilingual) SynthSTEL \cite{patel_styledistance_2025,qiu_mstyledistance_2025,wegmann_does_2021}.  {For sensitivity to genre-specific features, datasets like X-GENRE and MASC can be used \cite{kuzman_automatic_2023, ide_masc_2008}.}
            \item Predefined features: {Probing methods can be used to test sensitivity to predefined linguistic features. Tools like LFTK\footnote{
                LFTK is common, but no single tool is best (\autoref{sec:predefined-features}). We recommend testing tools (\href{https://annawegmann.github.io/StyleSurvey/resources/code-and-tools.html}{\emoji{globe with meridians}}) on your in-domain datasets.
            }
             \cite{lee_lftk_2023} can be used to annotate the features.}
            \item Independence from other concepts: For content independence,  datasets like the style-or-content variant of the STEL tasks have been used  \cite{patel_styledistance_2025,qiu_mstyledistance_2025,wegmann_same_2022}. To distinguish style from dialectal features, benchmarks like EnDive \cite{gupta_endive_2025} can be used. Independence from further concepts can be tested with datasets listed under ``object of study''.
        \end{itemize}
    \end{infopara}

    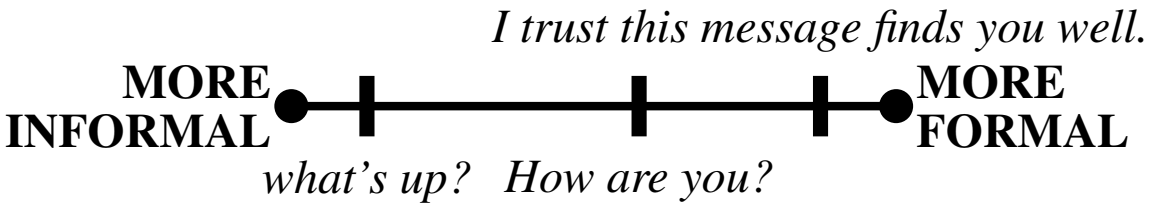
\begin{figure}[t]
    \centering
    \begin{subfigure}[t]{\columnwidth}
        \begin{tikzpicture}[font=\fontsize{9}{9}\selectfont]
            \draw[ultra thick] (-4.5,0) -- (-0.5,0);
            \filldraw[black] (-4.5,0) circle (3pt) node[anchor=east] {\shortstack[r]{\textbf{MORE}\\\textbf{INFORMAL}}};
            \filldraw[black] (-0.5,0) circle (3pt) node[anchor=west] {\shortstack[l]{\textbf{MORE}\\\textbf{FORMAL}}};

            \node at (-4.2,0.5) {};
            \draw[line width=1mm] (-4,0.2) -- (-4,-0.2);
            \node[align=center] at (-4,-0.5) {\textit{what's up?}};

            \draw[line width=1mm] (-2.20,0.2) -- (-2.20,-0.2);
            \node[align=center] at (-2.20,-0.5) {\textit{How are you?}};

            \draw[line width=1mm] (-1.0,0.2) -- (-1.0,-0.2);
            \node[align=center] at (-1.0,0.5) {\textit{I trust this message finds you well.}}
            ;
        \end{tikzpicture}
        \label{fig:formality-continuum}
    \end{subfigure}\vspace{-1.5\baselineskip}

    \caption{\textbf{Style is relative.}
        \label{fig:style-graded}
        It might be more difficult or less interesting to make categorical judgments about a text's style in isolation than, for example, judging if a text is more formal than another on a formality continuum.
        As \newcite{irvine2001style} writes on page 22,
        \textit{``It is seldom useful to examine a single style in isolation''} and
        \textit{``attention must be directed to relationships among styles---to their contrasts, boundaries and commonalities.''}
    } \vspace{-.4cm}
    \end{figure}

        \begin{infopara}[datasetTeal]{\emoji{question} Treat style as relative}
        Style is inherently relative \cite{irvine2001style}.
        For example, it might be clearer or more relevant to judge if a text (e.g., \emph{How are you?}) is more formal than another (e.g., \emph{What's up?}) rather than if it is formal in isolation; see also App.~\autoref{fig:style-graded}.
        This may require new solutions in training and evaluation---for example, curating training data with hard positives or negatives positioned in relation to each other or testing if representations correctly rank sentences along a style dimension.
        \end{infopara}

    \section{Opportunities with style embeddings} \label{sec:motivation-style-measurement}

    \vspace{-0.3\baselineskip}\summarybox{
        Style representations can make crucial contributions to the modern NLP pipeline
        and to applications of NLP methods.
    }\vspace{0.6\baselineskip}

    We provide a selection of applications enabled by style representations with more in \autoref{app:style-enables} (e.g., authorship attribution, improving generalization). These applications can largely
    be attempted by prompting LLMs (e.g., style transfer with LLMs, cf.~\citealp{toshevska_llm-based_2025}). However, we see representations and prompting as complementary: As mentioned in \autoref{sec:introduction}, representations can substantially decrease computational cost (e.g., \autoref{tab:av-llm}), have proven useful in the past (e.g., via steering vectors for style transfer, cf.~\citealp{liang_controllable_2024}), and have the potential to become a foundational, cheap tool for even more applications.

    \label{sec:motivation-curation}
    \label{sec:enable-nlp-pipeline}

    \paragraph{Diversify style in evaluation datasets}
    Both style and content influence human preference judgments \cite{cai_how_2024,chen-etal-2024-humans,stylearena2024,singhal_long_2024}.
    However, state-of-the-art performance is often established only on content tasks (mostly NLU and reasoning) using texts with limited stylistic variation \cite{guo_benchmarking_2025,truong_persona-augmented_2025},
    which may obfuscate a model's ability to generalize to other domains or
    generate diverse or preferred styles \cite{maini_phi_1_5}.%
    {With style representations, benchmarks could be composed based not only on what they test, but also on whether their datasets or tasks cover different or expected regions of the embedding space.

    \paragraph*{Style transfer \& personalization} {
    Style representations can help generate text in a specific style \cite{zhang_survey_2023}
    by providing a target style vector to condition \cite{ficler_controlling_2017,horvitz-etal-2024-tinystyler,horvitz2024paraguide} and evaluate generation models on \cite{chim_evaluating_2025,horvitz-etal-2024-tinystyler,horvitz2024paraguide,jangra_evaluating_2025,
    liu_recap_2023}.
    For personalization, style embeddings could be used to recognize the style of individuals and infer their preferences before adapting generated text to them \cite{liu_recap_2023,liu_survey_2025,zhang_personalized_2025}.
    Other promising applications include paraphrasing \cite{horvitz2024paraguide}, style preservation in machine translation \cite{michel-neubig-2018-extreme,rabinovich-etal-2017-personalized}, or increasing accessibility (e.g., simplifying a text for a non-expert \citealp{anschutz_disimproved_2025,cao-etal-2020-expertise,chi-etal-2023-learning,surya-etal-2019-unsupervised}).

   \paragraph{Curate diverse (multi-stage) training
   datasets} Manipulating and diversifying the style of texts in in-context learning examples as well as pre- and post-training datasets---for example, by balancing across registers
   or rephrasing in different styles---has increased output diversity and performance across stylistic variation \citep{chen2024diversity,lambert_tulu_2025,levy_diverse_2023,maini_rephrasing_2024}.
   Curriculum learning (or multi-stage training)
   has found renewed success recently \cite{allal_smollm2_2025,ettinger_olmo_2025,walsh_2_2025}, but how stylistic diversity should vary across stages remains unclear.
   Style representations could be used to {monitor the overall stylistic diversity of a dataset} \cite{nguyen_we_2025}, {rephrase training data in diverse styles (cf.~style transfer)}, and select data points for training that increase or decrease stylistic diversity along a curriculum.

   \label{motivation-modeling}

  \paragraph{Machine text detection}
    Recent work~\citep{bevendorff-etal-2025-two,elkhatat_evaluating_2023,gehrmann-etal-2019-gltr, kumarage2023stylometricdetectionaigeneratedtext, sun_idiosyncrasies_2025,uchendu-etal-2020-authorship} shows that LLMs exhibit idiosyncrasies that distinguish their writing from human writing.
    Detectors that
    use style embeddings
    have been effective in in-domain and cross-domain settings~\citep{kim_leveraging_2025, rivera_soto_few-shot_2023}.
    {Similar classification tasks, including translationese detection \cite{rabinovich-wintner-2015-unsupervised}, might also profit from style representations.}

    \paragraph{Privacy} On the flip side of attribution and detection is the task of obfuscating
    someone's identity \cite{potthast_overview_2018}.
    Style representations can help determine if text that has been anonymized, such as via paraphrasing, sufficiently removes
    someone's style and protects their privacy \cite{aggazzotti2026-content,alperin-etal-2025-masks,bao-carpuat-2024-keep,shokri-etal-2025-personalized}.

\section{Conclusion}\label{sec:conclusion}

    {
    We hope to have demonstrated the potential of style representations for the NLP community. We believe that
    style representations, just as semantic embeddings, can become foundational across fields, with broad applications like {retrieving documents with a \mbox{(dis-)}similar style to a  query \cite{cao_writing_2025}},
    tracking style shift in dialogue in sociolinguistics \cite{dong-collaborative-growth}, or
    analyzing literary text in the digital humanities \cite{hicke_looking_2025},
    with current embeddings already seeing significant adoption.
    \emoji{megaphone} We call on researchers to use clearer definitions of style, create representations for languages other than English, more explicitly disentangle evaluation and training approaches, and develop evaluation methods into a standard. We invite the community to contribute to keeping our style representation overview webpage \href{https://annawegmann.github.io/StyleSurvey/}{\emoji{globe with meridians}} up to date with new references, models and datasets.
   }

\section*{Limitations}
\label{sec:limits}

    \textbf{Style definitions are English-centric.}
     We mainly discuss definitions of style considered by American scholars (cf.~\autoref{def:style-sociolinguitics}), and we give examples of predefined features mainly for English (cf.~\autoref{sec:predefined-features})---for instance, ``\emph{g}-dropping'' is an English-specific  marker. Different scripts and languages will usually need different predefined features and have a different history regarding style definitions and sociolinguistic research (see also \citealp{ball_sociolinguistics-world}). While we include considerations of predefined features for other languages, we leave other traditions of style definitions and detailed discussions of predefined features in other languages for future work.

    \paragraph{We consider style mostly for text.}
    Many of the examples and citations in this paper refer to text-based style since the
    style research in NLP has focused on written language. But linguistic style also manifests, and is perhaps better studied, in other modalities like speech (e.g., tone of voice), gestures, and vision (e.g., image generation). We leave considerations for
    other modalities for future work.

 \paragraph*{Why not use a different term instead of style?}
 {\begin{quote}%
        \textit{...the extremely broad and ambiguous reference of the term [style] in everyday use has not made its status as a technical linguistic term very appealing.}

        \hfill--- {David Crystal}
    \end{quote}%
    }
Scholars (e.g., \citealp{crystal2011dictionary}) have argued against using the term style
due to its increasingly vague and colloquial use.
Instead, researchers have opted to describe the specific phenomenon they are interested in (e.g., syntactic variation) and use less over-defined terms (e.g., language variation). While that can be helpful, we argue that using the term style is still worthwhile: (i) The term is used regularly in NLP (200
papers in the ACL Anthology use ``style'' in the title or abstract in 2024)
highlighting the interest in the term; (ii) style seems to provide a more concise and intuitive label than alternatives like ``distinctive patterns in the used language varieties'' or ``systematic variation in textual features'';
and (iii) the term style can draw from decades of theoretical foundation in stylometry and sociolinguistics.

\paragraph*{Style is a concept used in many fields. Why focus on the ones discussed in the paper?}
 {\begin{quote}%
        \textit{[...] the most immediate problem to be solved in the attack on sociolinguistic structure is the quantification of the dimension of style.}

        \hfill--- {William Labov in \citet{labov1973sociolinguistic}}
    \end{quote}%
    }
 We focus on concepts of
 style used in NLP, sociolinguistics, linguistics, stylometry, forensic linguistics, and corpus linguistics (\autoref{sec:style-definitions} and \autoref{app:style-fields}). To the best of our knowledge, these are the most active areas already using, or intuitive areas that could profit from using, computational methods for analyzing style. Further, we believe that sociolinguistics is particularly relevant to consider, as its study of the interaction between language and society has unique potential to inform NLP methods \cite{dong-collaborative-growth}, especially as NLP models are increasingly used within, and have growing impact on, society.

\section*{Ethical considerations}

Integrating more language styles, and with it social factors, into NLP is a double-edged sword: There are clear advantages to integrating more diversity into NLP models and, specifically, representing minorities to increase the fairness, performance and representativeness of NLP models \citep{bird-yibarbuk-2024-centering,grieve2025sociolinguistic,hovy-2015-demographic,hovy-yang-2021-importance,markl-etal-2024-language}; however, making NLP models more sensitive to social factors could also make them a threat to privacy across social groups \citep{brennan2012adversarial,elazar-goldberg-2018-adversarial,li-etal-2018-towards,lison-etal-2021-anonymisation}.
The performance
on tasks like author profiling---the task of recovering  author characteristics based on the text they wrote \citep{nguyen2013old,rangel2013overview}---could
increase, resulting in a large potential for misuse, such as the following examples:
(1) Author profiles could be used to identify and profile individuals or political dissenters \citep{hovy-spruit-2016-social};
(2) Author profiling could be used for predatory ad targeting, which might show gambling ads to vulnerable groups or not show job postings to certain social groups \citep{dudy-etal-2021-refocusing};
(3) Author profiles could lead to data leakage, such as making health conditions recoverable for insurance companies that might increase their rates for certain individuals \citep{dudy-etal-2021-refocusing}.
This conflict between privacy and fairness has been described as one of the ``dual-use problems'' in NLP by \citet{hovy-spruit-2016-social}.
We aim to improve fairness without compromising individual privacy and safety but acknowledge that progress in one might sometimes come at the expense of the other. \emoji{megaphone} Therefore, we {encourage researchers in the NLP community to engage with the dual-use problem more actively and work on techniques to make the design of language models and representations more sensitive to human values}, as suggested in \citet{dudy-etal-2021-refocusing}, without actively working on approaches to make sensitive data recoverable from texts. We further encourage researchers to actively anonymize datasets used for modeling and the evaluation of style representations.
We confirm that we have read and abide by the ACL Code of Ethics. Besides those mentioned, we do not foresee immediate risks of our work.

{\section*{Acknowledgments}
We thank the anonymous ARR reviewers for their constructive comments. Further, we thank Nicholas Andrews, Ana Lopes, Albert Gatt, Christoph Purschke, and Jack Grieve for feedback on earlier drafts. We also thank our respective groups at Utrecht University and Johns Hopkins University for constructive discussions. Any remaining errors are our own. Anna Wegmann and Dong Nguyen are supported by the ERC Starting Grant DataDivers 101162980.}

\bibliography{custom,zotero-references.bib,anthology}
\appendix

\newpage
\section{Paper Selection} \label{app:paper-selection}

{

{For the (socio-)linguistic background (\autoref{sec:style-definitions}), we started with well-known and recommended textbooks by computational sociolinguists, including \newcite{biber_conrad_2009}, \citet{coupland2007style}, \citet{crystal_english_style}, and \citet{eckert_style_2001}, then moved to cited and citing work like \citet{labov1973sociolinguistic} and \citet{eckert2012three} with a snowball approach. Additional works were recommended to us after circulating first drafts among experts in the field, e.g., \citet{ball_sociolinguistics-world}.}

{For style representations (\autoref{sec:style-measurements}) and evaluation methods (\autoref{sec:measurement-evaluations}), we started from papers about well-known neural style representation models (cf.~\autoref{tab:model_comparison}) and manually searched the ACL Anthology for papers including ``style representation'' or ``style embedding'' in the abstract (retaining those about training and evaluating neural and non-neural representations). Work on non-neural and predefined features was also taken from survey papers and papers that cited our collected sociolinguistic background work as well as the PAN shared tasks. We expanded this set with a snowball approach (following both citing and cited work) and consulted experts in the field. For applications of style representations (\autoref{sec:motivation-style-measurement}), we screened papers that cited our pool of style representation papers.}

}

\newpage
\section{Additional figures and tables} \label{app:figurestables}

\paragraph{\autoref{tab:overview-style-operationalizations}} shows an overview of various predefined feature style operationalizations (\autoref{sec:predefined-features}).

    \begin{table*}[t]
    \centering\small
    \begin{threeparttable}
    \begin{tabular}{p{2cm}p{3cm}p{9.7cm}}
        \toprule
        \textbf{Type} & \textbf{Variable} & \textbf{Examples} \\
        \midrule
        \textbf{PHONETIC} & postvocalic /r/ & more or less clear pronunciation of /r/ sound after vowel \citep{labov1973sociolinguistic} \\
            & intervocalic /t/ & full/flapped /t/ voicing between two vowel sounds (\emph{writer} $\rightarrow$ \emph{rider}) \citep{bell-audience-design} \\
            & ... & \\
        \midrule
         \multirow{2}{2cm}{\textbf{MORPHO\-LOGICAL}} & word endings & $g$-dropping
            \citep{campbell2007accent}, gerunds \cite{biber_1995} \\
            & nominalizations & ending in \emph{-tion}, \emph{-ment} \\
            & verb morphology & \emph{be} as a main or auxillary verb \cite{biber_1995} \\
            & ... & \\
        \midrule
         \textbf{LEXICAL} & word/token counts & number of words/tokens \cite{Stamatatos_AA-survey}  \\
            & word/token ratios & ratio of types to tokens, ratio of short/long words to token count, etc. \cite{altakrori2021} \\
            & word/token n-grams & for $n$ of various lengths \cite{abbasi2008,Stamatatos_AA-survey} \\
            & word length & average word length \cite{biber_1995}, also cf.~\citet{grieve_aa} \\
            & sentence length & distribution of average sentence length, cf.~\citet{grieve_aa}\\
            & vocabulary richness & hapax (dis)legomena, Yule's I/K, number of unique tokens \cite{abbasi2008,Stamatatos_AA-survey} \\%
            & function words & grammar-functioning words, e.g., \emph{the}, \emph{be}, \emph{to}
            \cite{abbasi2008,federalist_papers,Stamatatos_AA-survey} \\
            & pronoun use & word frequency distributions of 1st, 2nd,... person pronouns \cite{biber_1995,LIWC} \\
            & hedge words & \emph{at about}, \emph{something like} as hedges in Biber MDA features; \emph{maybe}, \emph{perhaps} in tentative dimension in LIWC \\
            & quantifiers & \emph{each}, \emph{all} as quantifier words or \emph{everybody}, \emph{anybody} as quantifier pronouns \cite{biber_1995} \\
            & ... & \\
        \midrule
          \textbf{SYNTACTIC} & POS counts & noun, verb, adjective,... \cite{abbasi2008,biber_1995} \\
            & POS n-grams & for various $n$ \cite{abbasi2008,weerasinghe2020} \\

            & passive voice & agentless passives \cite{biber_1995} \\
            & subordination features & \emph{that} relative clause vs.~\emph{wh}- relative clause (e.g., \emph{the dog that} vs.~\emph{the dog who}) \cite{biber_1995} \\
            & negation & \emph{need no water} as negative concord \cite{eckert2008variation}; \emph{not} in analytic negation \cite{biber_1995}, negation words in LIWC \\
            & invariant \emph{be} & \emph{He be working}  \cite{rickford1994addressee} \\
            & zero copula & \emph{She nice} \cite{rickford1994addressee} \\
            & ... &
            \\
        \midrule
        \textbf{DISCOURSE}    & contraction use & \emph{can't} vs. \emph{cannot} (contractions list\tnote{1}, \citet{biber_1995})  \\
            & discourse particle & \emph{well}, \emph{now} \cite{biber_1995} \\
            & readability & Flesch Reading Ease, Flesch Kincaid Grade Level, etc. (Python's \textsf{textstat}\tnote{2}) \\
            & compression & train a compression model on one text and use it to estimate how similar in style another text is, cf.~\citet{Stamatatos_AA-survey} \\
            & ... & \\
        \midrule
         \textbf{ORTHO\-GRAPHIC}
            & character types
                & hashtags, emojis, exclamation marks \cite{clarke-grieve-2017-dimensions}; uppercase characters, digits \cite{Stamatatos_AA-survey} \\
            & character n-grams & for various $n$ \citep{abbasi2008,Stamatatos_AA-survey} \\
            & lengthening  & \emph{cooool} \cite{nguyen_word_2020} \\
            & number substitutions & \emph{2day} \cite{crystal2008txtng} \\
            & misspellings & common misspellings list\tnote{3} \\
            & acronyms/abbreviations & common shortened forms list\tnote{4} \\
            & ... & \\
        \bottomrule
        \end{tabular}
    \begin{tablenotes}\small
    \item[1] \url{https://en.wikipedia.org/wiki/Wikipedia:List_of_English_contractions}
    \item[2] \url{https://pypi.org/project/textstat/}
    \item[3] \url{https://en.wikipedia.org/wiki/Wikipedia:Lists_of_common_misspellings/For_machines}
    \item[4] \url{https://en.wikipedia.org/wiki/SMS_language}
    \end{tablenotes}
    \caption{\textbf{Overview of predefined feature style operationalizations used in different fields.}\label{tab:overview-style-operationalizations}
    Specific linguistic features that have been used to operationalize style and examples of each are categorized by linguistic level:
    phonetic (i.e., pronunciation, sound patterns), morphological (i.e., word structure, inflection), lexical (i.e., word choice), syntactic (i.e., sentence structure),  discourse (i.e., larger structure), and orthographic (i.e., spelling, punctuation).
    Note that the categorizations might overlap, e.g., \emph{g}-dropping might also be considered an orthographic or phonological variable, and character n-grams might encode different morphemes.
    These features have been investigated separately \citep{campbell2009nature} and collectively (e.g., \citealp{abbasi2008,biber_1995,neal_aa-survey,Stamatatos_AA-survey}). This table was inspired by and partially filled with elements from other tables of stylometric features in these and other sources. For further references and examples consider \citet{grieve_aa} and \citet{biber_1995}.}
    \end{threeparttable}
    \end{table*}

\clearpage
\newpage

\section{Motivating examples} \label{app:motivating-experiments}

{We provide examples that demonstrate the usefulness of style embeddings in different settings: when looking at reasoning traces written by different models \autoref{app:s1}, when comparing human-written texts to synthetic rephrases \autoref{app:paraphrases}, and when comparing essays written by different groups of native speakers \autoref{app:native_language_clustering}.}

\subsection{Reasoning traces in the s1 dataset} \label{app:s1}

The style of reasoning traces might be important to consider for the performance of reasoning models \cite{lippmann_style_2025}.\footnote{
    Note that \newcite{lippmann_style_2025}'s definition of style does not fully align with the definition used in this paper (e.g., including ``non-linear thinking'' as a style).
} We compare the style of reasoning traces of different reasoning models in \autoref{figure-1} and \autoref{fig:s1-math500}.

    \begin{figure}[!t]
    \centering
    \includegraphics[width=0.49\linewidth]{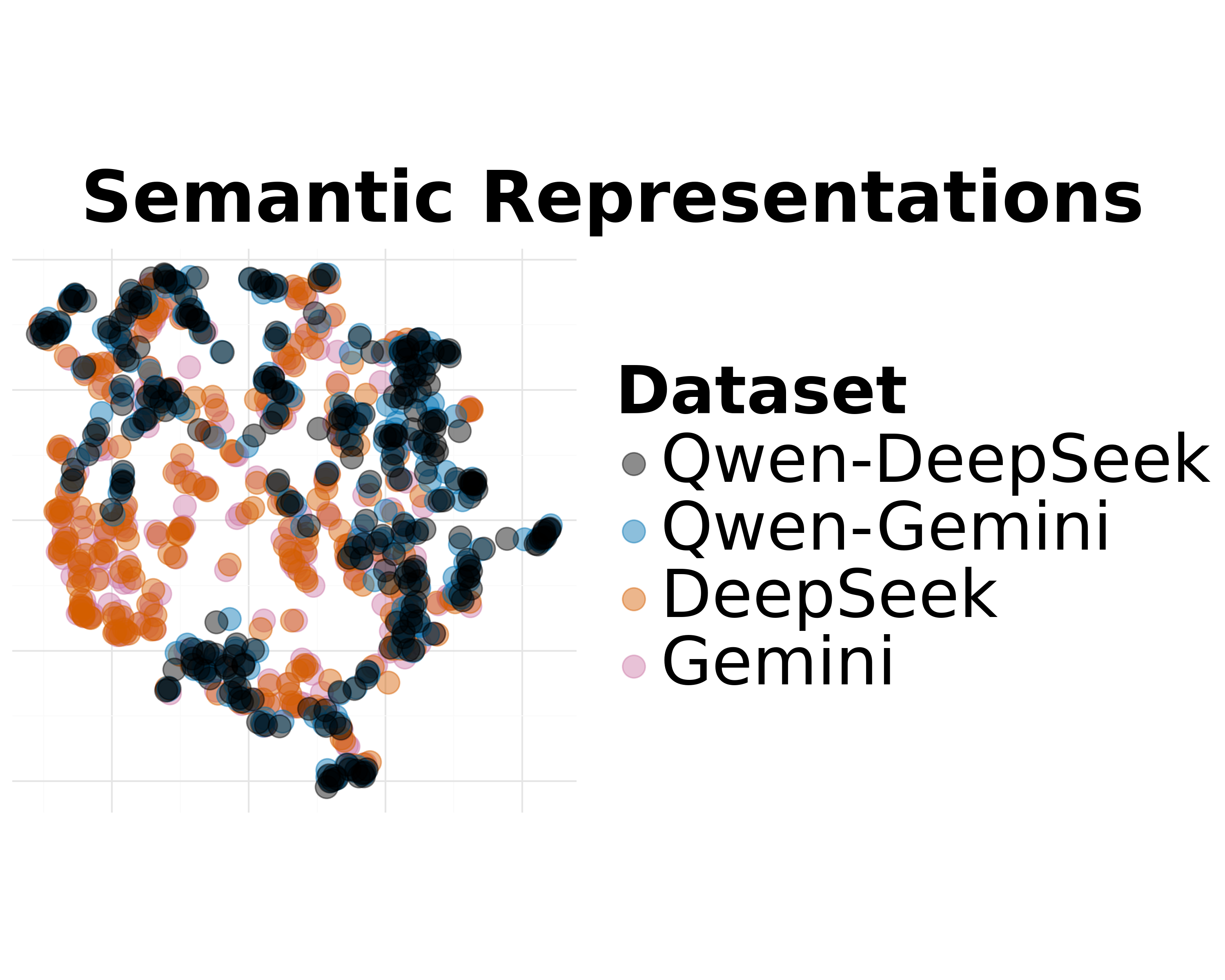}
    \includegraphics[width=.49\linewidth]{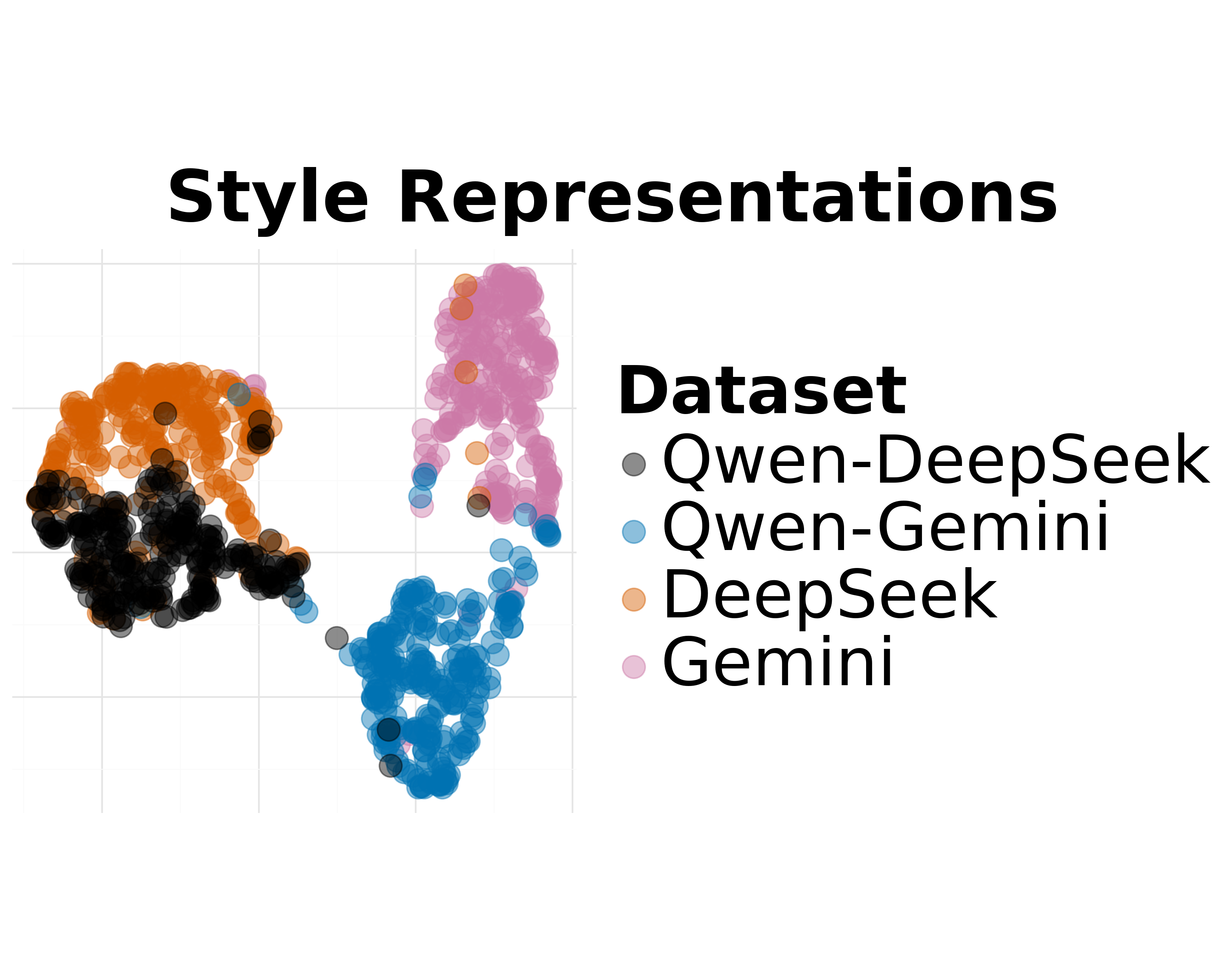}
    \caption{\label{fig:s1-math500}\textbf{Style representations of distilled Qwen models are close to teacher models}
        We compare reasoning traces on s1 from DeepSeek and Gemini models \cite{muennighoff_s1_2025} and reasoning traces on Math500 \cite{hendrycks_measuring_2021} generated by the Qwen models distilled on the s1 DeepSeek and Gemini traces respectively.
        The style representations (right) place the student models closer to their respective teacher, while the semantic representations (left) cluster by problem set (i.e., s1 and Math500).
    }
    \end{figure}

\paragraph{Setup for \autoref{figure-1}} We created \autoref{figure-1} using the first 500 elements of the s1 datasets provided by \citet{muennighoff_s1_2025} with reasoning traces generated by Gemini Flash Thinking Experimental and DeepSeek R1 \cite{deepseek-ai_deepseek-r1_2025}.\footnote{``gemini\_thinking\_trajectory'' and `deepseek\_thinking\_trajectory'' column in \url{https://huggingface.co/datasets/simplescaling/s1K-1.1}} We used a semantic representation model\footnote{\url{https://huggingface.co/sentence-transformers/all-mpnet-base-v2}} and a style representation model\footnote{\url{https://huggingface.co/AnnaWegmann/Style-Embedding}} and UMAP ~\citep{mcinnes2020umapuniformmanifoldapproximation} with default settings.

{\paragraph{Setup for \autoref{fig:s1-math500}} We compare the semantic and style representations of reasoning traces written by the DeepSeek and Gemini teacher models and their respective distilled Qwen student models created by \citet{muennighoff_s1_2025}.
We take the first 270 s1 teacher reasoning traces as provided by \citet{muennighoff_s1_2025}.
As the student models were trained on this dataset, we query them on a  different dataset to avoid memorization artifacts. We use the first 270 Math500 problems\footnote{\url{https://huggingface.co/datasets/HuggingFaceH4/MATH-500}} \cite{lightman_lets_2023}.
We generate reasoning traces with the Qwen student models fine-tuned on Gemini\footnote{\url{https://huggingface.co/simplescaling/s1-32B}} and DeepSeek\footnote{\url{https://huggingface.co/simplescaling/s1.1-32B}} traces.
\autoref{fig:s1-math500} shows the UMAP visualization as before.
For the style embeddings, the traces of the student models lie close to the teacher models.
In contrast, the semantic embeddings cluster by problem set (i.e., s1 vs. Math500), not by teacher model.}

\subsection{Rephrases of the MRPC dataset} \label{app:paraphrases}

    \begin{figure}[t]
        \centering
        \includegraphics[width=0.49\linewidth]{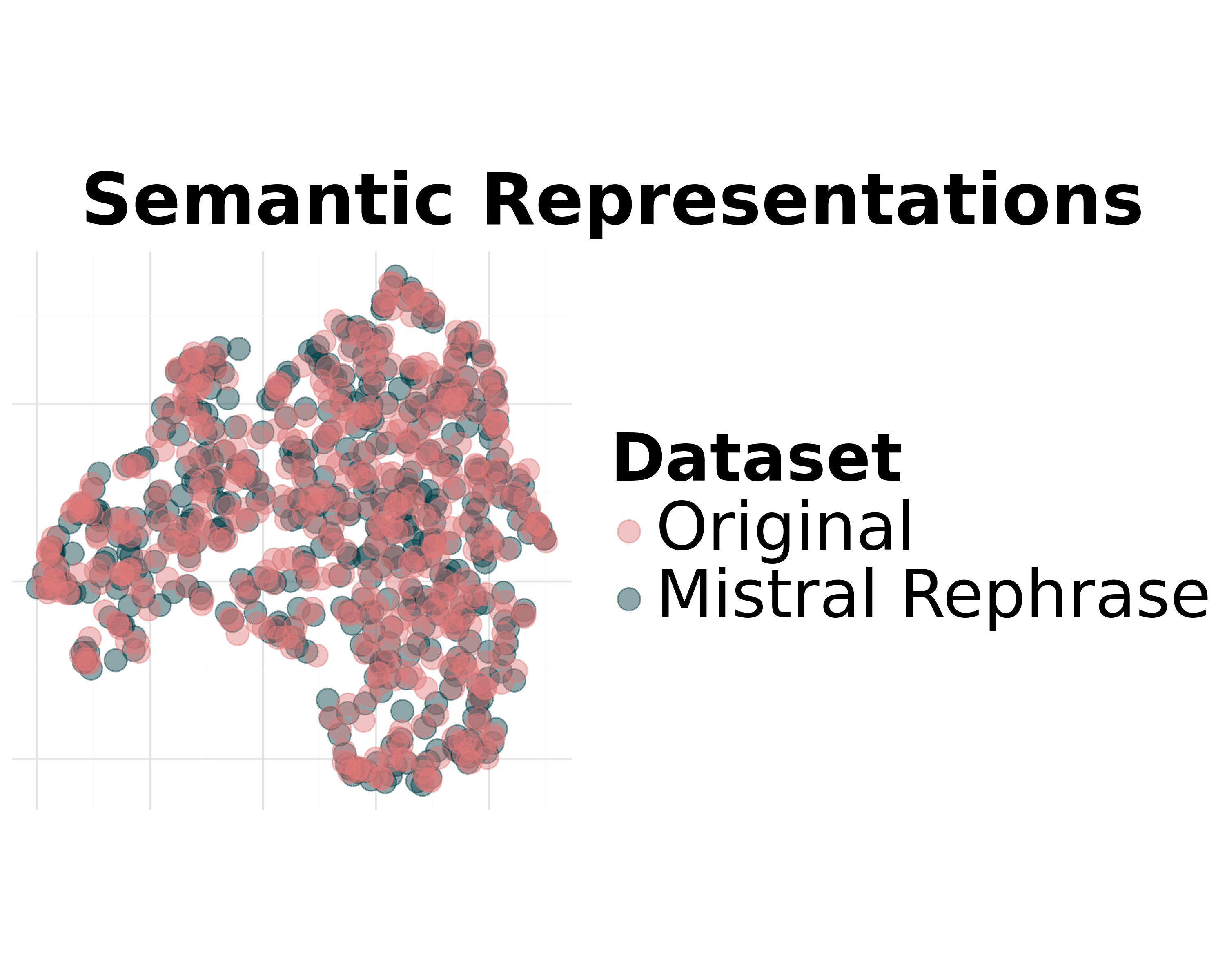}
        \includegraphics[width=.49\linewidth]{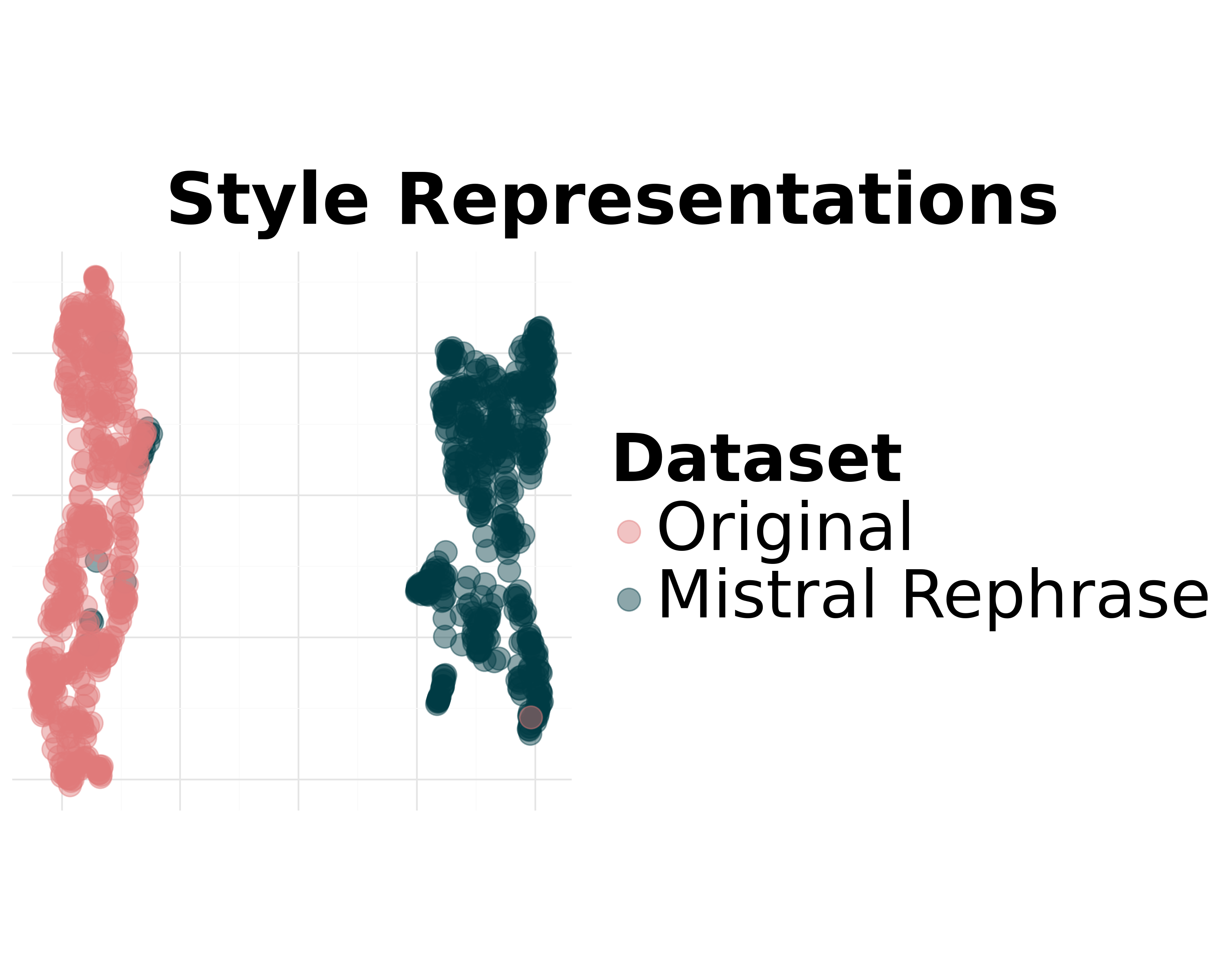}

        \caption{\label{fig:mrpc-umap}\textbf{Comparing semantic and style representations of LLM-rephrases}
            We compare MRPC sentences  \cite{dolan-brockett-2005-automatically} and their LLM-generated ``Wikipedia-style'' rephrases using prompts from \citet{maini_rephrasing_2024}. Style embedding models (right) can easily distinguish between the original and the LLM-rephrased sentences, while semantic embeddings (left) overlap. Studying stylistic diversity of LLM-rephrases is relevant as stylistic rephrasing is increasingly used in dataset curation for pre- and post-training.
        }
    \end{figure}
Using synthetic data in pre- and post-training is increasingly common.

\paragraph{Setup of \autoref{fig:mrpc-umap}}
We take the prompt from \citet{maini_rephrasing_2024} and use the Mistral-7B-Instruct-v0.1 model\footnote{\url{https://huggingface.co/mistralai/Mistral-7B-Instruct-v0.1}} \cite{jiang2023mistral} to create Wikipedia-style rephrases of the first 500 elements of the MRPC dataset \cite{dolan-brockett-2005-automatically}.  We use the same models as in \autoref{app:s1} for the semantic and style representations as well as hyperparameters for the UMAP visualization. Style representations clearly distinguish the LLM rephrases from the original sentences, while semantic representations do not (\autoref{fig:mrpc-umap}).

\subsection{Clustering writers of English by native language}\label{app:native_language_clustering}

    We created~\autoref{fig:native_language_identification} using the ETS Corpus of Non-Native Written English (LDC2014T06)~\citep{blanchard2014ets}.
    The corpus is comprised of English essays written by speakers of $11$ non-English native languages as part of an international test of academic English proficiency, TOEFL (Test of English as a Foreign Language).
    We used LUAR
    \citep{rivera_soto_learning_2021}, a style representation model trained on the authorship verification task.
    Each point in the figure is an embedding of $5$ TOEFL essays written by authors of the same native language picked at random.
    We reduce the dimensionality to two components using UMAP~\citep{mcinnes2020umapuniformmanifoldapproximation} with default settings.
    Although the style representation was initially trained on the ``idiolectal" authorship verification task (distinguishing authors based on their distinctive language use),~\autoref{fig:native_language_identification} reveals that it also captures features indicative of the writer's native language.

\subsection{Comparing to prompting} \label{app:prompting}

      \begin{table}[t]
    \centering
    \small
    \begin{tabular}{lrrrr}
    \toprule
    \textbf{Model} & \textbf{AUC} & \textbf{Acc@0.8} & \textbf{TFLOPs} & \textbf{USD} \\
    \midrule
    StyleDistance & \textbf{.69} & \textbf{.66} & $\approx13$ & - \\
    GPT-5.2 & .56 & .56 & $>89k$
        & 1.61 \\

    \bottomrule
    \end{tabular}
    \caption{\label{app:tab:av-llm}
    Style embeddings can outperform LLMs on authorship verification with far fewer FLOPs (see \autoref{app:prompting}). Acc@0.8 = Accuracy at threshold 0.8 \vspace{-0.5\baselineskip}
    }
    \end{table}

    We compare StyleDistance embeddings
    \cite{patel_styledistance_2025} and GPT-5.2.

    \paragraph{Setup} For GPT-5.2, we use linguistically informed (LIP) prompts taken from \newcite{huang_can_2024}. We compare both on the authorship verification task using 500 pairs of Reddit comments. Specifically, we take the first 250 triples of the test split used in  \newcite{wegmann_same_2022}, split into two authorship verification pairs that share one text (i.e., (A, B, C) $\rightarrow$ (A, B), (A, C)). The original dataset was constructed to make content cues less helpful to solve the task; as a result, we assume that models need to have learned a certain level of content-independence to perform well.

    \paragraph{Results} Results are shown in \autoref{tab:av-llm} and again with AUC in App.~\autoref{app:tab:av-llm}. We measure the area under the receiver operating curve (AUC) and the accuracy at a threshold of 0.8 (Acc@0.8), finding that StyleDistance outperforms GPT-5.2 while being more efficient than GPT-5.2 as well.
    We report order-of-magnitude TFLOPs using 2*N(active parameters)*T(tokens) based on  \citealp{kaplan_scaling_2020}. {We use a lower bound estimate for the active parameters for GPT-5.2, specifically 200B parameters.}
    This result shows that style embeddings can be orders of magnitude more efficient as well as more performant than SOTA LLMs at style tasks like authorship verification.

\section{Additions to style conceptualizations} \label{app:style-background}

     \paragraph*{Fully separating style and semantic meaning might be impossible.}
 {\begin{quote}
    \textit{Sociolinguists generally think of styles as different ways of saying the same thing. In every field that studies style seriously, however, this is not so.}

    \hfill--- {Penelope Eckert in \citet{eckert2008variation}}
    \end{quote}
    }
    A precise separation of semantic meaning and style poses practical challenges. It has been argued that, for example, only \newcite{labov1973sociolinguistic}'s original object of study---phonological variables---can leave semantic meaning untouched, whereas all other variables, including lexical and syntactic variables, will necessarily change the semantic meaning \citep{campbell2010sociolinguistic,lavandera1978does,sun-etal-2023-dialect}.
    Additionally, \citet{eckert2008variation,eckert2012three} argues that using a certain style systematically connects an utterance to the social world, and that style thus influences social meaning. Others argue that any two forms must necessarily contrast in meaning \citep{clark1992conventionality}.
    Some work in sociolinguistics sidesteps the problem of meaning equivalence by studying when speakers use one form rather than another in a given context without claiming the forms are equivalent in general \citep{campbell2010sociolinguistic,Christensen_Jensen_2022}.
    Nonetheless, we believe that attempting to separate style and semantic meaning has practical uses (see \autoref{sec:def-style-NLP} or
    \citealp{Weiner_Labov_1983}).

    \label{app:style-fields}
    \paragraph*{Style across research fields} Several fields study linguistic style in some capacity.
    As discussed in the paper, \emph{sociolinguistics} examines the relationship between language and society with a focus on language change and variation \citep{eckert2008variation,labov1973sociolinguistic}. \textit{Corpus linguistics} is the descriptive study of how language is actually used by analyzing text corpora (e.g. \citealp{biber_1995,biber_conrad_2009}). Typical applications might include comparing language between different genres like scientific papers and news articles.
    \textit{Forensic linguistics} involves the study of style in the context of law and crime investigation and is typically interested in recognizing a style or \textit{idiolect} that helps distinguish an investigated individual  \citep{coulthard2004author}. Practical insights from forensic linguistics also reciprocally influence \textit{stylistics} and \textit{stylometry}, which more generally study linguistic style in language. Stylometry applications include investigating the style of literary authors \citep{holmes1985analysis} or attributing disputed literary works \citep{burrows_delta,federalist_papers,Stamatatos_AA-survey}.
    Style in \emph{NLP} has, for example, been investigated to characterize authors (e.g., age or gender in \citealp{koppel2002automatically,nguyen2013old}), detect stylistic inconsistencies \citep{collins2004detecting,Stamatatos_AA-survey}, and adapt styles in machine translation \citep{niu-etal-2017-study,niu-etal-2018-multi,rabinovich-etal-2017-personalized}. Linguistic style also plays a significant role in related fields like \emph{psycholinguistics}, or even in \emph{communication} and \emph{marketing}, such as by influencing consumer engagement \citep{munaro2024,shabbirhusain2024} and purchases \citep{ludwig2013}.

    Note that these fields are not strictly separable. Methods from corpus linguistics can inform sociolinguistics, forensic linguistics can use methods from stylometry, and so on. Further, there are several fields that can be connected to linguistic style that we do not specifically discuss here, such as \textit{discourse analysis}, \textit{digital humanities}, \textit{linguistic anthropology},
    and \textit{sociology}.

\section{Available Tools and Models}\label{app:nlp-additions}

    We provide an overview of available predefined and automatically-learned representation extraction tools.

   \paragraph*{Available predefined feature extraction tools}%

\renewcommand{\arraystretch}{1.5}
    \begin{table*}[p]
    \centering\small
    \begin{tabular}{p{2.7cm}p{3cm}p{1.5cm}p{1.6cm}p{4.8cm}}
    \toprule
    \textbf{Tool} & \textbf{Original Purpose} & \textbf{Language / Platform} & \textbf{Type} & \textbf{Link} \\
    \midrule
    spaCy \newline \citep{spacy2020} & General text processing & Python & library &
        {\scriptsize\url{github.com/explosion/spaCy}} \\[6pt]

    Stanza \newline \citep{qi2020} & General text processing & Python & library &
        {\scriptsize\url{https://github.com/stanfordnlp/stanza}} \\[6pt]

    NLTK \newline \citep{nltk} & General text processing & Python & library &
        {\scriptsize\url{github.com/nltk/nltk}} \\[6pt]

    PAN 2020 AV \newline \citep{weerasinghe2020} & AV & Python & Task subm. &{\scriptsize\url{github.com/janithnw/pan2020_authorship_verification}} \\

   PAN 2021 SCD \newline \citep{strom2021} & SCD & Python & Task subm. &
        {\scriptsize\url{github.com/eivistr/pan21-style-change-detection-stacking-ensemble}} \\

   PAN 2019 SCD \newline \citep{zuo2019} & SCD & Python & Task subm. &
        {\scriptsize\url{github.com/chzuo/PAN_2019}} \\[6pt]

    PAN 2018 SCD \newline \citep{zlatkova2018} & SCD & Python & Task subm. &
        {\scriptsize\url{github.com/machinelearning-su/style-change-detection}} \\

    LFTK \newline \citep{lee_lftk_2023} & Stylometric feature extraction (no n-grams) & Python & library &
        {\scriptsize\url{github.com/brucewlee/lftk}} \\

    {ELFEN} \newline \citep{maurer-2026-elfen} & {Stylometric feature extraction} & Python & library &
        {\scriptsize\url{https://github.com/mmmaurer/elfen/}} \\

    {Gram2Vec} \newline \citep{zeng2024gram2vec} & {Stylometric feature extraction} & Python & library &
        {\scriptsize\url{https://github.com/eric-sclafani/gram2vec}} \\

    StyloMetrix \newline \citep{okulska2023} & Stylometric feature extraction (no n-grams) & Python & library &
    {\scriptsize\url{github.com/NASK-NLP/StyloMetrix}} \\

    BiberPlus \newline \citep{alkiek_neurobiber_2025} & Biber-style feature extraction & Python & library &
        {\scriptsize\url{github.com/davidjurgens/biberplus}} \\

    {NeuroBiber \newline \citep{alkiek_neurobiber_2025}} & Biber-style feature extraction & HF & Model &
        {\scriptsize\url{huggingface.co/Blablablab/neurobiber}} \\

    {MAT \newline \citep{nini_mat}} & Biber-style feature extraction & Python & library &
        {\scriptsize\url{github.com/andreanini/multidimensionalanalysistagger}} \\

    {StyloSpeaker \newline \citep{aggazzotti2025-stylospeaker}} & Speech transcript feature extraction & Python & library &
        {\scriptsize\url{github.com/caggazzotti/styloSpeaker}} \\

    {Stylo (R) \newline \citep{r-stylo}} & Stylometric authorship analysis & R & library &
        {\scriptsize\url{github.com/computationalstylistics/stylo}} \\

     {idiolect (R)} \newline \citep{idiolect} & {Stylometric authorship analysis} & R & library &
        {\scriptsize\url{https://andreanini.github.io/idiolect/index.html}} \\

    {JStylo (Java) \newline \citep{jstylo}} & Stylometric authorship analysis & Java & App &
        {\scriptsize\url{github.com/psal/jstylo}} \\

    {LIWC \newline \citep{LIWC}} & Ling./psych. categories & SW (GUI) & App &
        {\scriptsize\url{www.liwc.app/}} \\

    {JGAAP \newline \citep{juola2009jgaap}} & Stylometric + n-gram features & SW (GUI) & App &
        {\scriptsize\url{evllabs.github.io/JGAAP/}} \\

    {Signature \newline \citep{signature}} & Stylometric + n-gram features & SW (GUI) & App &
        {\scriptsize\url{www.philocomp.net/texts/signature.htm}} \\

    {Coh-Metrix \newline \citep{graesser2004}} & Text cohesion and discourse features & SW (GUI) & App &
        {\scriptsize\url{soletlab.asu.edu/coh-metrix/}} \\
    \bottomrule
    \end{tabular}
    \caption{
    \textbf{Comparison of common tools for extracting predefined features} The table summarizes their original purpose, programming language or platform, type of resource, and URL.
    Abbreviations: \textbf{AV} = authorship verification, \textbf{Task subm.} = shared-task submission, \textbf{SCD} = style change detection, \textbf{HF} = Hugging Face, \textbf{App} = standalone application, \textbf{SW} = non-programming software. These tools particularly work for English, but see our Github for tools/papers for other languages:
    \url{https://annawegmann.github.io/StyleSurvey/}.
    }
    \label{tab:tools_comparison}
    \end{table*}
\renewcommand{\arraystretch}{1}

    \begin{table*}[h!]
    \centering\small
    \setlength{\tabcolsep}{4pt}
    \begin{tabular}{lccccc}
    \toprule
    \textbf{Model} & \textbf{Training Task} & \textbf{Languages} & \makecell{\textbf{Content / Style}\\\textbf{Disentanglement}} & \textbf{Interpretable?} & \textbf{Tasks*} \\
    \midrule
    \href{https://huggingface.co/rrivera1849/LUAR-MUD}{LUAR} \cite{rivera_soto_learning_2021}
    & AV & English & Weak & No & AR, MTD \\
    \href{https://huggingface.co/AnnaWegmann/Style-Embedding}{CISR} \cite{wegmann_same_2022}
    & AV & English & Medium & No & AV, MTD \\
    \href{https://huggingface.co/StyleDistance/styledistance}{StyleDistance} \cite{patel_styledistance_2025}
    & AV & English & Strong & No & AV, ST \\
    \href{https://huggingface.co/StyleDistance/mstyledistance}{mStyleDistance} \cite{qiu_mstyledistance_2025}
    & AV & Multiple & Strong & No & AV, ST \\
    \href{https://ajayp.app/posts/2023/11/learning-interpretable-embeddings-via-llms/}{LISA} \cite{patel_learning_2023}
    & AV & English & Strong & Yes & Unknown \\
    \href{https://huggingface.co/Blablablab/multilingual-style-representation}{MSR} \cite{kim_leveraging_2025}
    & AV & Multiple & Medium & No & AR, MTD \\
    \href{https://huggingface.co/AIDA-UPM/star}{STAR} \cite{huertas2024understanding}
    & AV & English & Weak & No & AR, CL \\
    \bottomrule
    \end{tabular}
    \caption{
    \textbf{Comparison of open-source learned style representation models} The categorization is based on key dimensions including the languages supported, the measured strength of content/style disentanglement, interpretability, and the specific downstream tasks the models are have been found useful for.
    *Note that the models may be useful for more tasks than stated here, the analysis is based on the authors' experience with them.
    Acronym Definitions: \textbf{AR} = Authorship Retrieval, \textbf{AV} = Authorship Verification, \textbf{MTD} = Machine-Text Detection, \textbf{ST} = Style Transfer, \textbf{CL} = Clustering
    }
    \label{tab:model_comparison}
    \end{table*}

       There are a multitude of tools available that automatically extract predefined features from text. The choice of tool and feature set, though, depends on various factors, such as preferred programming language, the nature of the data, and the goal of the task. Therefore, best practice is to systematically compare multiple feature sets, sometimes across tools, for each specific use case. Python tools include but are not limited to spaCy \cite{spacy2020}, Stanza \cite{qi2020}, and NLTK \cite{nltk}
       for general text processing, PAN submissions for authorship attribution \cite{weerasinghe2020}
       and style change detection tasks (\citet{strom2021},
       \citet{zlatkova2018},
       LFTK \cite{lee_lftk_2023} and StyloMetrix \cite{okulska2023}
       for extracting numerous stylometric features (but not n-grams), NeuroBiber and BiberPlus \cite{alkiek_neurobiber_2025}
       for extracting Biber-style features, and StyloSpeaker \cite{aggazzotti2025-stylospeaker}
       for extracting speech transcript features. Non-Python stylometric authorship tools include Stylo \cite{r-stylo}
       and idiolect \cite{idiolect} in R and JStylo in Java \cite{jstylo}.
       Software that does not require programming includes LIWC \citep{LIWC},
       which groups words into linguistically and psychologically meaningful categories; JGAAP \cite{juola2009jgaap}
       and Signature \cite{signature},
       which extract stylometric and n-gram features; and Coh-Metrix,
       which can measure more complex features like text cohesion \cite{graesser2004}.
        We summarize these tools in~\autoref{tab:tools_comparison}.

   \paragraph*{Available automatically-learned models}%
   To the best of our knowledge, the openly available learned style representation models on HuggingFace are CISR\footnote{\url{https://huggingface.co/AnnaWegmann/Style-Embedding}} \cite{wegmann_same_2022}, StyleDistance\footnote{\url{https://huggingface.co/StyleDistance/styledistance}} \cite{patel_styledistance_2025}, mStyleDistance\footnote{\url{https://huggingface.co/StyleDistance/mstyledistance}} \cite{qiu_mstyledistance_2025}, LUAR\footnote{\url{https://huggingface.co/rrivera1849/LUAR-MUD}} \cite{rivera_soto_learning_2021}, Multilingual Style Representation or MSR\footnote{\url{https://huggingface.co/Blablablab/multilingual-style-representation-Llama-3.2}} \cite{kim_leveraging_2025} and STAR\footnote{\url{https://huggingface.co/AIDA-UPM/star}} \cite{huertas2024understanding}. Another openly model available via a private sharing site is LISA\footnote{ \url{https://ajayp.app/posts/2023/11/learning-interpretable-embeddings-via-llms/}} \cite{patel_learning_2023}. \citet{Boenninghoff2019b} and \citet{zhu_idiosyncratic_2021} release their training code but no model weights are easily available (anymore).
    Following the discussion in~\autoref{sec:embedding-based}, some style representations may capture more semantic features than others, and thus may prove to be more useful for different downstream tasks.
    We summarize these models in~\autoref{tab:model_comparison}.

    \section{Additions to the challenges of style representations} \label{app:challenges-representations}

    {We discuss additional challenges when creating style representations, extending \autoref{sec:future-style-representations}.}

        \begin{infopara}[datasetTeal]{\emoji{question}
        Improving training
        }
        There are several other areas in training that remain underexplored,
        including fine-tuning newer encoder models {(e.g., \citealp{alshomary_layered_2025} experiment with ModernBERT)}, designing tokenizers specifically for style representations \citep{wegmann-etal-2025-tokenization}, and pooling not only the last, but several or all, encoder layers \cite{alshomary_layered_2025}.\end{infopara}

    \begin{infopara}[datasetTeal]{\emoji{question} \textbf{Automatic feature selection}}
        There is no standard set of predefined features that works across tasks and domains (\autoref{sec:predefined-features}). {Future work could attempt to either develop strategies to select predefined features that work best for different kinds of tasks and data or to develop an ensemble method that combines features dynamically.}
    \end{infopara}

     \begin{infopara}[datasetTeal]{\emoji{question} \textbf{Including language modeling objectives}}
        Previous work found that fine-tuning pretrained transformer models on style tasks can curiously lead to reduced performance on some style tasks compared to the pretrained base model \cite{patel_styledistance_2025,wegmann_does_2021}. This might be connected to a difference in the object of study for the training and evaluation tasks. For example, using individuals as the object of study (e.g., using authorship verification as the training task) might lead to unlearning stylistic attributes that vary for the same individual (e.g., the formality of their writing across online forums, job applications, and other contexts). When aiming to learn general-purpose style representations, it might be necessary to include further stylistic or continued language modeling objectives like masked language modeling.
    \end{infopara}

     \begin{infopara}[datasetTeal]{\emoji{question} \textbf{Improve content-independence}} This was already mentioned in the main paper, but we highlight this point for more clarity again. ``Generally, few style representations score highly on content-independence (\emoji{wrench} App. \autoref{tab:model_comparison}) and the field might benefit~from more exhaustive content disentanglement'', see \autoref{sec:discriminant-validity}. Consider current content-disentanglement strategies in \autoref{sec:embedding-based}.
     \end{infopara}

    \section{Additions to the challenges of evaluating style representations}
    \label{app:challenges-evaluation}

    We discuss additional challenges when evaluating style representations, extending \autoref{sec:challenge-evaluation}.

    \begin{infopara}[datasetSalmon]{\emoji{megaphone}
    Evaluate interpret- and explainability
    }
    The evaluation of learned style representations on predefined features (e.g., using probing methods \citealp{vulic-etal-2020-probing, aoyama-schneider-2022-probe}) is promising to pursue, as it can build on rich literature in linguistics and stylometry (\autoref{def:style-sociolinguitics}, \autoref{sec:predefined-features}) and can help make learned representations more interpretable.
     Further, there is only limited work
     on
     explaining learned
     style spaces.
     \citet{Boenninghoff2019b} analyze attention weights. \citet{alshomary_latent_2025} generate explanations on why embeddings cluster certain authors.
    It could also be useful to further evaluate style representations using
    mechanistic interpretability approaches to make sense of neuron activations and hidden representations (c.f. \citealp{rai2024practical,hsu_circuit-encoder}).
    \end{infopara}

    \begin{infopara}[datasetTeal]{\emoji{question}
    Leverage measurement theory}
    In the social sciences, measures are commonly assessed for \emph{reliability} (do measures return the same result with repeated measurement?) and \emph{validity} (do measures capture the concept of interest?). Measurement theory could provide the evaluation of style embeddings and the construction of style benchmarks with a theoretical framework, highlight gaps, and provide inspiration for future methods.
	\emoji{wrench} See \newcite{Trochim2015ResearchMT} for more on measurement theory.
    \end{infopara}
    We give some specific examples of how measurement theory
    might be applied for style embeddings and benchmarks:%

	For style embeddings, \emph{convergent validity} (i.e., does the measure show similar measurement for similar concepts?) might be assessed by testing that texts that have a similar style have similar representations. This could be done by perturbing texts in stylistically inconsequential ways (e.g., by swapping out named entities like ``Maria has style.'' to ``Emma has style.'') and comparing their embeddings. \emph{Discriminant validity} (i.e., Is the measure not sensitive to concepts it should not be related to?) might be assessed by confirming that texts that change in other aspects than style (e.g., content) are still embedded similarly. This has been assessed before by evaluating content-independence (\autoref{sec:measurement-evaluations}). \emph{Predictive validity} (i.e., Can the measure be used to predict something that it should be predictive of?) might be assessed by evaluating performance on downstream tasks that should be able to make use of style representations, such as style classification or style transfer tasks (\autoref{sec:measurement-evaluations}).
    \emoji{wrench} See also  \newcite{fang_evaluating_2022} for further inspiration.

	For style benchmarks, \emph{reliability} (i.e., Is the measure giving the same results with repeated measurement?) might be improved by making sure that the same seeds are used when applying the benchmarks---for example, when using style classification tasks and a classifier is trained on top of embeddings.
    \emoji{wrench} See also \newcite{bean_measuring_2025} for further inspiration related to benchmark \emph{validity}---for example, they suggest to employ sampling strategies like stratified sampling that are representative of the task space.

    \section{Additions to opportunities with style embeddings} \label{app:style-enables}

     We discuss additional opportunities that style  representations can enable, extending \autoref{sec:motivation-style-measurement}.

    \paragraph*{Authorship attribution}
    Style representations can improve performance on authorship verification and attribution tasks, including
    historical authorship attribution of disputed texts \cite{federalist_papers}, identifying harmful actors \cite{Arabnezhad_darkweb,saxena_matched_2025}, detecting plagiarism in educational contexts \cite{elkhatat_evaluating_2023}, and attributing speakers from speech transcripts \citep{aggazzotti_can_2024,aggazzotti2025-asr,hansen2023}.

    \paragraph*{Disentangle internal representations
    } It may be useful to disentangle {LLM-internal representations of
    style}
    to allow models to turn style information on or off as needed. Disentanglement approaches have helped cross-domain generalization \cite{yang-etal-2023-distribution,zheng-lapata-2022-disentangled} and might also
    help cross-style generalization.
    This can be especially relevant for stylistic tasks (e.g., authorship attribution) that should rely on style information, and for semantic tasks (e.g., reasoning) that should not rely on style information \cite{wegmann-etal-2025-tokenization}. Disentanglement might work especially well with mixture-of-experts approaches \cite{artetxe_efficient_2022}, with style-specific architectures (e.g., tokenizers) for relevant experts.

    \paragraph{Considering style in annotations}
   Human-written texts and labels can include spurious correlations as a result of annotation instructions \cite{gururangan-etal-2018-annotation}.
   Style representations could be used to {monitor the output of annotation efforts}, and ultimately, to distinguish instructions that evoke more stylistically diverse annotations.

    \paragraph*{Bias identification and reduction} As mentioned  (\autoref{sec:introduction}), language models are often biased against certain styles, including those associated with marginalized groups. Approaches detailed in \autoref{sec:enable-nlp-pipeline}, like curating training and evaluation datasets with more diverse styles, can improve performance across styles and thus reduce model bias. Further, it might be possible to use style representations to identify biased behavior of a trained model: For example, representations might be used to
    cluster question texts of similar styles and
    compare model performances across them.

    \paragraph*{Develop style measures}
    With style measures we mean the broader class of methods and metrics that include style representations. One might, for example, develop a metric that measures the formality of a text, returning values between 0 and 1. Style representations are similarly quantitative measures of stylistic properties, but they typically encode (latent) stylistic dimensions in a vector space. In this study, we focus on style representations, but they can be applied to develop style metrics.

    \subsection{Challenges in the application of style representations}
    \label{challenges-in-application}

        We discuss two challenges in the application of style representations to different problems.

         \paragraph*{Circular evaluation in style transfer}
        When performing generative tasks conditioned on style representations, such as
        {authorship} style transfer,
        difficulties can arise when comparing models.
        Various works~\citep{horvitz2024paraguide, horvitz-etal-2024-tinystyler, khan_learning_2024} train authorship style transfer models with the aid of style embedding models (\autoref{sec:embedding-based}) but also evaluate the adherence to the target style using style embedding models.
        When comparing two systems like ParaGuide~\citep{horvitz2024paraguide} and StyleMC~\citep{khan_learning_2024}, the former trained with CISR embeddings~\citep{wegmann_same_2022} and the latter with LUAR embeddings~\citep{rivera_soto_learning_2021}, it remains unclear which embedding space to use for evaluation
        without giving either model undue advantage.
        We encourage the community to investigate  additional possibilities for evaluation (e.g., based on predefined features, cf.~\autoref{sec:eval-predefined-features}) or establish a standard representation for training as well as evaluation.

        \paragraph*{Should we even care about styles for user-facing LLMs?}
        Some recent work shows that more human-like outputs by LLMs might be dispreferred by humans and might lead to increased anthropomorphism \cite{cheng_humt_2025, sandoval_my_2025}. This hints at a complex set of desiderata NLP researchers should consider when building LLMs and when using representations to steer LLMs toward generating texts in different styles. However, what style of output is preferred remains highly contextual (i.e., dependent on the setting) \cite{sandoval_my_2025}, and
        we believe that training on stylistically diverse corpora remains essential for LLMs to understand and engage with diverse human styles.

    \clearpage
    \newpage
    \section{Intended use and licenses for used artifacts}
    We only use models and datasets for motivating examples in our survey. We discuss their licenses and intended use below.

    \subsection{Datasets} \label{app:datasets}

    \paragraph{s1k} We use the s1k dataset provided by \newcite{muennighoff_s1_2025} and accessed at \url{https://huggingface.co/datasets/simplescaling/s1K-1.1}. The dataset was shared with an MIT license, which we adhere to.

    \paragraph{MRPC} We use the MRPC dataset provided by \newcite{dolan-brockett-2005-automatically}. The dataset is available on the Microsoft website at \url{https://www.microsoft.com/en-us/download/details.aspx?id=52398}. No license information is easily available. However, it is a widely used and shared dataset, and the paper mentions it is for the express purpose of stimulating research.

    \paragraph{Math500} We use the Math500 dataset provided by \newcite{lightman_lets_2023}. It was shared with an MIT license by OpenAI. See \url{https://github.com/openai/prm800k/}.

    \paragraph{Style Embedding Data} We use the Style Embedding data provided by \newcite{wegmann_same_2022} at \url{https://huggingface.co/datasets/AnnaWegmann/StyleEmbeddingData}. No license information is easily available but it has been publicly shared.

    \paragraph{ETS Corpus of Non-Native Written English}

    We use the ETS Corpus of Non-Native Written English (also known as TOEFL11 or LDC2014T06) provided by \newcite{blanchard2014ets}.
    It is accessed via the Linguistic Data Consortium (LDC) at \url{https://catalog.ldc.upenn.edu/LDC2014T06}.
    The dataset is distributed under a specific LDC user license agreement restricted to non-commercial research use, which we adhere to.

    \subsection{Models}

    \paragraph{CISR} We use \citet{wegmann_same_2022}'s CISR model at {\url{https://huggingface.co/AnnaWegmann/Style-Embedding}}. No clear license information is given, but the model was published in a research paper encouraging further use.

    \paragraph{LUAR} We use \newcite{rivera_soto_learning_2021}'s LUAR model at \url{https://huggingface.co/rrivera1849/LUAR-MUD}, shared with an Apache 2.0 license, which we adhere to.

    \paragraph{SBERT} We use an SBERT \cite{reimers_sentence-bert_2019} semantic representation model, \url{https://huggingface.co/sentence-transformers/all-mpnet-base-v2}, shared with an Apache 2.0 license, which we adhere to.

    \paragraph{Mistral} We use \newcite{jiang2023mistral}'s Mistral-7B-Instruct-v0.1 model, \url{https://huggingface.co/mistralai/Mistral-7B-Instruct-v0.1}. The model was shared with an Apache 2.0 license, which we adhere to.

    \paragraph{s1 models} We use \newcite{muennighoff_s1_2025}'s fine-tuned Qwen models on Gemini (\url{https://huggingface.co/simplescaling/s1-32B}}) and DeepSeek (\url{https://huggingface.co/simplescaling/s1.1-32B}). Both models are shared with an Apache 2.0 license, which we adhere to.

    \paragraph{StyleDistance} We use \newcite{patel_styledistance_2025}'s StyleDistance model at \url{https://huggingface.co/StyleDistance/styledistance}. It was shared with a MIT license, which we adhere to.

    \section{Identifying or offensive content in datasets}
    We use small existing datasets only for motivating examples (see \autoref{app:motivating-experiments}). We do not release datasets. The small used Reddit slice might contain some offensive content. We do not expect the other used datasets (\autoref{app:datasets}) to include offensive content as they are reasoning datasets, crowd-worker created paraphrases, and TOEFL essays. However, the TOEFL essays might include some personally identifying content.
    We did not take steps to remove identifiable cues or offensive content. We hope that the effect is negligible as the datasets were already publicly accessible and we only use them as motivating examples.

    \section{Use of AI Assistants}

    We used ChatGPT, GitHub Copilot, and Claude Code for coding, to look up commands, and to generate individual functions for plotting. Generated functions were tested w.r.t. expected behavior.
    We used AI assistants (mostly Claude and ChatGPT) for concise rephrasing and grammatical error correction in writing.

    \section{Model Size and Budget}

    We only ran motivating experiments (see models and experimental setup in \autoref{app:motivating-experiments}). Note that the experiments are not part of our main contributions. We used a total of $\approx$1GPU hour with one A100.

\end{document}